\documentclass[10pt,twocolumn,letterpaper]{article}

 \usepackage[pagenumbers]{cvpr} 

\definecolor{cvprblue}{rgb}{0.21,0.49,0.74}
\usepackage[pagebackref,breaklinks,colorlinks,allcolors=cvprblue]{hyperref}

\usepackage[utf8]{inputenc} 
\usepackage[T1]{fontenc}    
\usepackage{hyperref}       
\usepackage{url}            
\usepackage{booktabs}       
\usepackage{amsfonts}       
\usepackage{nicefrac}       
\usepackage{microtype}      
\usepackage{xcolor}         

\usepackage{graphicx}
\usepackage{amsmath}
\usepackage{amssymb}
\usepackage{natbib}
\usepackage{color}
\usepackage{colortbl}
\usepackage{multirow}
\usepackage{tabu}
\usepackage{pifont}
\usepackage{subcaption}
\usepackage{layouts}
\usepackage{makecell}
\usepackage{soul}
\usepackage{array} 
\usepackage{wrapfig}
\usepackage{algorithm}
\usepackage{algpseudocode}
\usepackage{cuted}

\def\pz{{\phantom{0}}}

\def\confName{CVPR}
\def\confYear{2027}

\title{REPR: Representation Reconstruction for End-to-End Tuning with Latent Diffusion Models}

\author{%
	Haowen Cui$^{1}$\footnotemark[1]\thanks{Equal Authors}
	\quad Ge Wu$^{2}$\footnotemark[1]
	\quad Shuo Chen$^{3}$\footnotemark[2]
	\quad Jiajun Zhu$^{4}$\
	\quad Chuanye Wang$^{5}$\\
	\quad Bo Dai$^{4}$
	\quad Xiang Li$^{2}$\
	\quad Jun Li$^{1,3}$
	\quad Jian Yang$^{1,3}$\footnotemark[2]\thanks{Corresponding Authors} \\
	$^{1}$PCA Lab, Nanjing University of Science and Technology \quad $^{2}$VCIP, Nankai University \\
	$^{3}$School of Intelligence Science and Technology, Nanjing University \\
	$^{4}$Afrai \quad $^{5}$Beihang University \\
}

\begin{document}
\twocolumn[{
	\maketitle
	\begin{center}
		\vskip -0.125in
		\captionsetup{type=figure}
		\includegraphics[width=1.\linewidth]{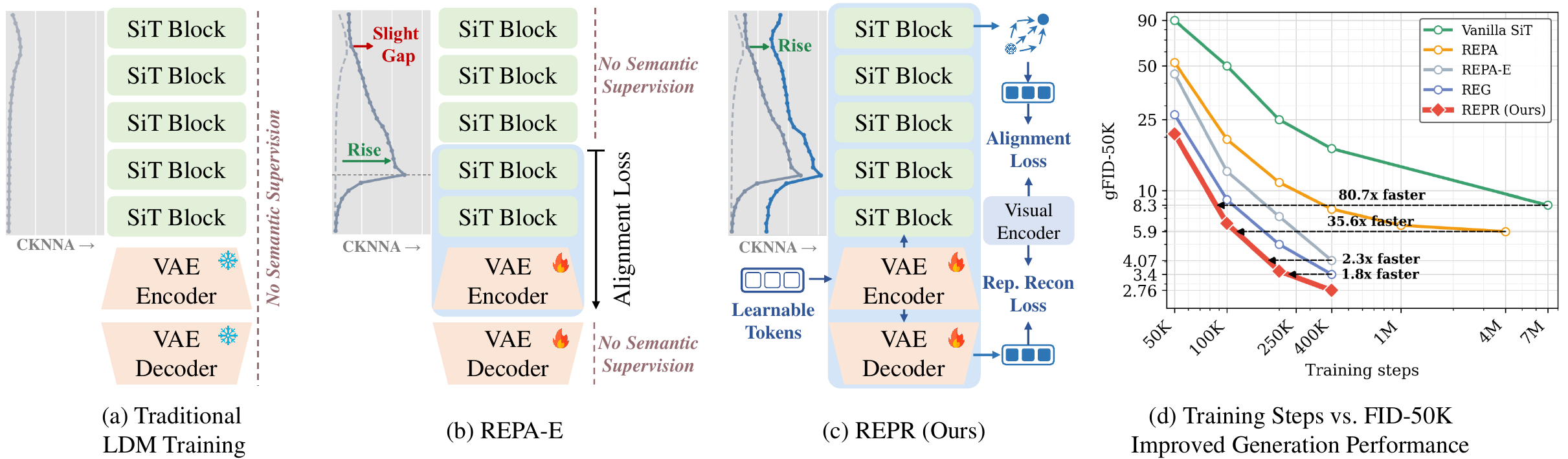}
		\caption{ {\textbf{Overview of REPR for end-to-end training of VAE and diffusion model.}} (a) Traditional latent diffusion models only update the diffusion model with a frozen VAE. (b) REPA-E unlocks end-to-end training through the representation alignment loss. (c) REPR extends semantic representations to the entire latent diffusion model paradigm for end-to-end training. (d) On ImageNet 256$\times$256, REPR demonstrates clear scalability with, training 80$\times$ and 35$\times$ faster than SiT and REPA, respectively.
		}
		\label{fig:intro}
	\end{center}
}
]

\begingroup
\renewcommand{\thefootnote}{\fnsymbol{footnote}}
\footnotetext[1]{Equal contribution.}
\footnotetext[2]{Corresponding authors.}
\endgroup

\begin{abstract}
Representation alignment has emerged as an effective approach for end-to-end training of latent diffusion models. However, semantic supervision from pretrained visual representations in existing end-to-end methods is confined to specific components of latent diffusion models. In this paper, we introduce \textbf{REP}resentation \textbf{R}econstruction (REPR), a new framework for end-to-end training that extends pretrained semantic supervision throughout the entire latent diffusion pipeline. REPR augments input images with learnable tokens and jointly encodes them using an VAE. The VAE is trained to reconstruct not only the image but also its pretrained visual representations, encouraging the latent space to retain semantic information alongside visual details. During denoising, REPR further aligns features of the clean latent estimated from the predicted velocity with the pretrained visual representations. These objectives together promote semantic consistency across autoencoding and denoising. On ImageNet at $256\times256$ resolution, REPR achieves a gFID of $2.76$ without classifier-free guidance after only $80$ end-to-end training epochs. Moreover, REPR demonstrates remarkable convergence acceleration, achieving 80$\times$ and 35$\times$ faster training than SiT and REPA, respectively.
\end{abstract}    
\section{Introduction}
\label{sec:intro}

Latent diffusion models~\citep{9878449} make image generation more efficient by learning a generative process in the compressed space. In this paradigm, a Variational Autoencoder (VAE) is first updated with the reconstruction loss, and then a diffusion model is trained with the frozen VAE. Transformer backbones such as DiT~\citep{peebles2023scalable} and SiT~\citep{ma2024sit} further improve the scalability of this paradigm. The effectiveness of latent diffusion models depends on the latent representations produced by the autoencoder. These representations must preserve information needed for image reconstruction while providing a distribution that the generator can learn efficiently. Recent studies show that semantic structure is an important factor in this process, beyond reconstruction fidelity alone~\citep{yao2025reconstruction, chen2025masked}.

Pretrained visual representations provide useful supervision for learning such semantic structure. REPA~\citep{yu2025repa} aligns intermediate noisy features with clean image representations from a frozen visual encoder, which accelerates diffusion training by transferring semantic information. REPA-E~\citep{leng2025repa} further leverages representation alignment to enable effective end-to-end tuning of the VAE and diffusion model. Its semantic objective propagates backward the diffusion backbone into the VAE encoder, allowing the latent space to adapt during generative training. This establishes representation guidance as an effective way of coordinating latent representation learning with diffusion modeling. However, this end-to-end optimization through intermediate feature alignment confines semantic information to the VAE encoder and the early layers of the diffusion model, leaving other components  without explicit semantic guidance. This limited scope of semantic supervision may constrain further improvements in generation performance.

To address this problem, we introduce \textbf{REP}resentation \textbf{R}econstruction (REPR), a new framework for end-to-end tuning of latent diffusion models. As shown in Fig. \ref{fig:intro}, REPR makes pretrained representations an explicit reconstruction target of the VAE, where learnable semantic tokens are jointly encoded with input images. The VAE decoder reconstructs the image alongside semantic tokens whose features recover pretrained visual representations. This joint reconstruction encourages the latent that retain both image content and semantic information. To preserve these semantics in the denoising process, we further align the feature of the clean latent estimated from the predicted velocity with the same pretrained representations. The resulting training framework extends pretrained semantic supervision to both the VAE autoencoding and the final denoising prediction. Experiments on ImageNet $256\times256$ demonstrate improvements in generation quality and training efficiency. After $80$ epochs of end-to-end training, REPR achieves a gFID of $2.76$ without classifier-free guidance, improving over REPA-E at the same training iteration. The learning curves in Fig. \ref{fig:intro}(d) show that REPR matches the respective reference quality of SiT and REPA using approximately $80\times$ and $35\times$ fewer training steps, respectively.

The main contributions of this work are summarized as follows:
\begin{itemize}
	\item We identify the lack of explicit semantic supervision throughout the latent diffusion pipeline as a limitation of existing end-to-end training.
	
	\item We propose REPR, a new framework for end-to-end training of latent diffusion models that combines representation reconstruction with clean latent alignment.
	
	\item We demonstrate improved generation quality and training step efficiency, achieving $80\times$ and $35\times$ faster training convergence than SiT and REPA, respectively.
\end{itemize}

\section{Related Work}
\label{sec:related}

\subsection{Latent Diffusion Model}
Latent diffusion models~\cite{9878449} reduce the computational cost of image synthesis by learning a generative process in the compressed space of a pretrained autoencoder, such as VAE~\citep{kingma2013auto}. This paradigm balances spatial compression with perceptual detail preservation, enabling efficient synthesis at high resolutions. DiT~\cite{peebles2023scalable} introduces transformers operating on latent patches as scalable denoising backbones. SiT~\cite{ma2024sit} extends this architecture through stochastic interpolants that support flexible transport paths and sampling procedures. This paradigm typically trains the autoencoder before fitting the generator to its fixed latent distribution. Recent studies show that reconstruction fidelity alone does not adequately characterize the suitability of a tokenizer for generation ~\citep{yao2025reconstruction, chen2025masked, zheng2026diffusion, shi2026latent}. VA-VAE~\cite{yao2025reconstruction} addresses the difficulty of modeling high dimensional latents by aligning tokenizer representations with pretrained vision features. MAETok~\cite{chen2025masked} combines masked modeling with auxiliary feature reconstruction to learn compact representations that support diffusion training. RAE~\cite{zheng2026diffusion} pairs pretrained representation encoders with trainable image decoders, allowing diffusion models to operate directly in semantic feature spaces.

\subsection{Representation Alignment for Generation}
Recent works have explored leveraging semantic representations to enhance generative modeling \citep{yu2025repa, wu2026representation, wang2025repa, kouzelis2025boosting, singh2026matters, kouzelis2026coevolving, chen2026aligning, pan2026semantics, petsangourakis2026reglue, jiang2026representation, wang2026sra, razavi2026representation, tong2026scaling, xiao2026divide}. REPA~\citep{yu2025repa} transfers such semantic knowledge through an auxiliary alignment objective. It matches intermediate features of noisy inputs to clean image representations from a frozen visual encoder. This supervision improves the convergence of diffusion transformers while strengthening their learned representations. iREPA~\citep{singh2026matters} further investigates the information transferred through alignment. Its findings emphasize the importance of spatial structure, motivating convolutional projection and spatial normalization of target features. Another line of work incorporates semantic representations into the generative process more explicitly. REG~\citep{wu2026representation} jointly denoises image latents with a global representation token obtained from a pretrained encoder. The resulting model generates image content together with its associated semantics. RECON ~\citep{razavi2026representation} supplies semantic tokens to later diffusion layers and retains the alignment projector to produce these tokens. 

\begin{figure*}[t]
	\centering
	\includegraphics[width=1\textwidth]{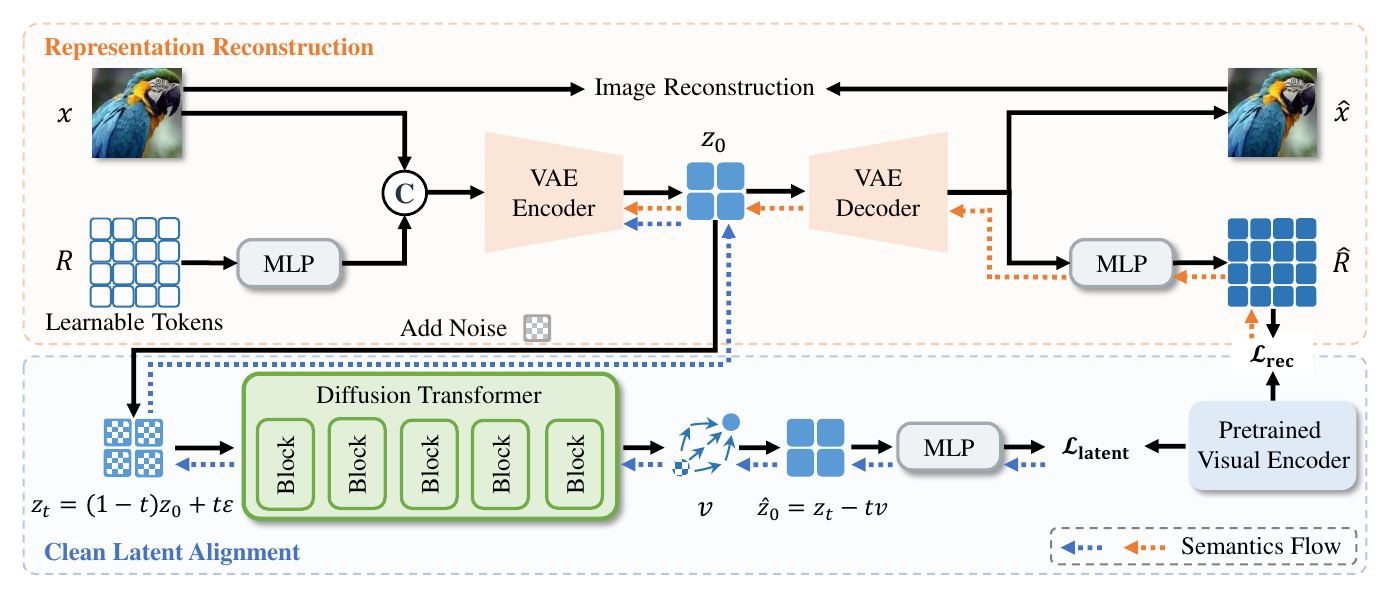}
	\caption{
		\textbf{Architecture of REPR.} The VAE jointly encodes the concatenation between the input image and learnable tokens into a latent, from which its decoder reconstructs both the image and pretrained visual representations. REPR aligns the clean latent  recovered from the predicted velocity with the visual representations. Representation reconstruction and clean prediction alignment together extend semantic supervision across the autoencoding and denoising pathways.
	}
	\label{fig:method_overview}
\end{figure*}

\subsection{End-to-End Latent Generative Model}
End-to-end latent generative modeling jointly learns image representations with their generative priors, allowing the latent space to adapt to distribution modeling. LSGM~\citep{vahdat2021score} develops a variational framework that couples a VAE with a score based generative prior. JetFormer~\citep{tschannen2025jetformer} and FARMER~\citep{zheng2026farmer} combine invertible normalizing flows with autoregressive models to optimize image likelihood through jointly learned representations. For compressive latent spaces, SimFlow~\citep{chen2026mimflow} stabilizes joint optimization of a VAE with a normalizing flow prior by fixing the posterior variance. MIMFlow~\citep{chen2026mimflow} adopts fixed latent noise while incorporating masked image modeling and auxiliary feature prediction. For latent diffusion transformers, REPA-E~\citep{leng2025repa} enables joint tuning through representation alignment. Its alignment objective propagates through the diffusion backbone to update the VAE, while gradients from the diffusion loss are blocked at the encoder. 
SpeeDiff~\citep{zhang2026speediff} provides additional pixel-level feedback by decoding a predicted clean latent from an intermediate noisy state. GenFirst~\citep{zheng2026genfirst} investigates direct joint optimization by explicitly balancing posterior entropy against prior fitting. 

\section{Method}
\label{sec:method}

We introduce REPR, a new framework for end-to-end tuning of latent diffusion transformers.
Our goal is to extend semantic supervision across the autoencoding and denoising pathways.
To this end, we introduce learnable tokens that are jointly encoded with an image and decoded to reconstruct its pretrained visual representations (Sec. \ref{sec:representation_reconstruction}).
We further align the clean latent estimated from the predicted velocity with the same semantic targets (Sec. \ref{sec:clean_prediction_alignment}).


\subsection{Preliminaries}
\label{sec:preliminaries}

\textbf{Latent generative modeling with SiT.}
Latent diffusion models~\citep{9878449} learn a generative model in the compressed space of a vae. Given an image $x$, the vae encoder defines a latent $z_0=E(x)$. The latent $z_0$ is mapped back to the image space by the vae decoder $\hat{x}=D(z_0)$. 

We adopt Scalable Interpolant Transformers (SiT)~\citep{ma2024sit} as the diffusion backbone. SiT connects clean latents to gaussian noise through a stochastic interpolant:
\begin{equation}
	z_t = \alpha_t z_0 + \sigma_t \epsilon,
	\qquad
	\epsilon \sim \mathcal{N}(0,I),
	\label{eq:interpolant}
\end{equation}
where $\alpha_t, \sigma_t \in [0, 1]$ control the interpolation trajectory between data and noise, and $t \in [0,1]$ is the timestamp. SiT $v_{\theta}$ predicts the velocity conditioned on $z_t$, $t$, and the class condition $c$. The training objective of SiT is
\begin{equation}
	\mathcal{L}_{\mathrm{diff}}
	=
	\mathbb{E}
	\left[
	\left\|
	v_{\theta}(z_t,t,c)
	-
	\left(\epsilon-z_0\right)
	\right\|_2^2
	\right].
	\label{eq:velocity_loss}
\end{equation}
Generation starts from the gaussian noise and follows the learned dynamics toward the clean latent distribution.

\textbf{Representation alignment.}
REPA~\citep{yu2025repa} improves diffusion training by aligning intermediate transformer features with representations from a frozen visual encoder. Let $f$ denote a pretrained visual encoder. For an image $x$, it produces patch features $y=f(x)\in\mathbb{R}^{N\times d}$, where $N$ is the number of patch tokens and $d$ is the feature dimensionality. Let $h_t^{(\ell)}$ denote the hidden features at transformer block $\ell$ of the diffusion model. A trainable projector $g_{\omega}$ maps these features into the teacher representation space. The alignment objective can be formulated as:
\begin{equation}
	\mathcal{L}_{\mathrm{repa}}
	=
	-\mathbb{E}
	\left[
	\frac{1}{N}
	\sum_{i=1}^{N}
	\operatorname{sim}
	\left(
	g_{\omega}(h_t^{(\ell)})_i,
	y_i
	\right)
	\right],
	\label{eq:intermediate_alignment}
\end{equation}
where $\operatorname{sim}(\mathbf{a},\mathbf{b})=\mathbf{a}^{\top}\mathbf{b}/(\|\mathbf{a}\|_2\|\mathbf{b}\|_2)$.

REPA-E~\citep{leng2025repa} extends this representation alignment to the VAE encoder for end-to-end tuning. It uses batch normalization to accommodate evolving latent statistics and prevents the diffusion loss from updating the VAE. The overall training loss is
\begin{equation}
	\begin{aligned}
		\mathcal{L}_\mathrm{repae} &= \mathcal{L}_\mathrm{diff} + \lambda_\mathrm{vae}\mathcal{L}_\mathrm{vae} + \lambda_\mathrm{repa}\mathcal{L}_\mathrm{repa},
	\end{aligned}
	\label{eq:repae_objectives}
\end{equation}
where $\mathcal{L}_\mathrm{vae}$ is the VAE regularization loss, $\lambda_\mathrm{vae}$ and $\lambda_\mathrm{repa}$ are the coefficients. We adopt this optimization principle as the foundation of our framework.

\subsection{Representation Reconstruction with Learnable Tokens}
\label{sec:representation_reconstruction}

REPA-E introduces semantic supervision through intermediate feature alignment. This objective does not explicitly constrain the representations recoverable through the VAE decoder. We extend semantic supervision to the decoding pathway by making pretrained visual representations an additional reconstruction target. The latent is trained to support both image reconstruction and semantic recovery.

\textbf{Learnable tokens.}
We introduce a set of learnable tokens $R=\{r_i\}_{i=1}^{N}\in\mathbb{R}^{N\times d}$. Each token corresponds to a spatial position in the target feature grid. These tokens are shared across images. Image-specific information is acquired through joint processing with the input image.

Given the input image $x$ and the learnable tokens $R$, we first map these tokens to a spatial map at the image resolution through a learnable projector $g_{\rho}$:
\begin{equation}
	s = g_{\rho}(R).
\end{equation}
We then concatenate $s$ with the RGB image along the channel dimension. Finally, the concatenated input is encoded by the VAE encoder to obtain a shared latent:
\begin{equation}
	\begin{aligned}
		\bar{x} &= [x;s], \\
		\quad z_0 &= E(\bar{x}),
	\end{aligned}
\end{equation}
where $[\cdot;\cdot]$ denotes the channel concatenation operation.

\textbf{Representation Reconstruction.}
Given the shared latent $z_0$, the VAE decoder reconstructs both visual appearance and semantic representations. We decode $z_0$ and separate the decoder output along the channel dimension into an image component $\hat{x}$ and a semantic token component $\hat{s}$. A learnable projector $g_{\kappa}$ maps the token component to reconstructed patch features:
\begin{equation}
	\begin{aligned}
		[\hat{x};\hat{s}]
		&=
		D(z_0), \\
		\hat{R}
		&=
		g_{\kappa}(\hat{s}),
	\end{aligned}
	\label{eq:joint_decoding}
\end{equation}
where $\hat{R}\in\mathbb{R}^{N\times d}$ follows the spatial correspondence of the target feature grid.

The image component $\hat{x}$ reconstructs the original image under the standard VAE objective $\mathcal{L}_{\mathrm{vae}}$. This objective combines pixel reconstruction, perceptual, and adversarial losses with KL regularization. The semantic token component is supervised by the patch features $y=f(x)$ extracted from the original image using the frozen visual encoder. We define the representation reconstruction loss as:
\begin{equation}
	\mathcal{L}_{\mathrm{rec}}
	=
	\mathbb{E}
	\left[
	\frac{1}{N}
	\sum_{i=1}^{N}
	\left\|
	\hat{r}_i-y_i
	\right\|_2^2
	\right].
	\label{eq:representation_reconstruction}
\end{equation}
Reconstructing these features requires semantic information to pass through the latent bottleneck and remain recoverable by the decoder. The resulting supervision guides both the VAE encoder and decoder, extending pretrained semantic knowledge throughout the autoencoding pathway.

\begin{figure*}[!t]
	\centering
	\includegraphics[width=1\textwidth]{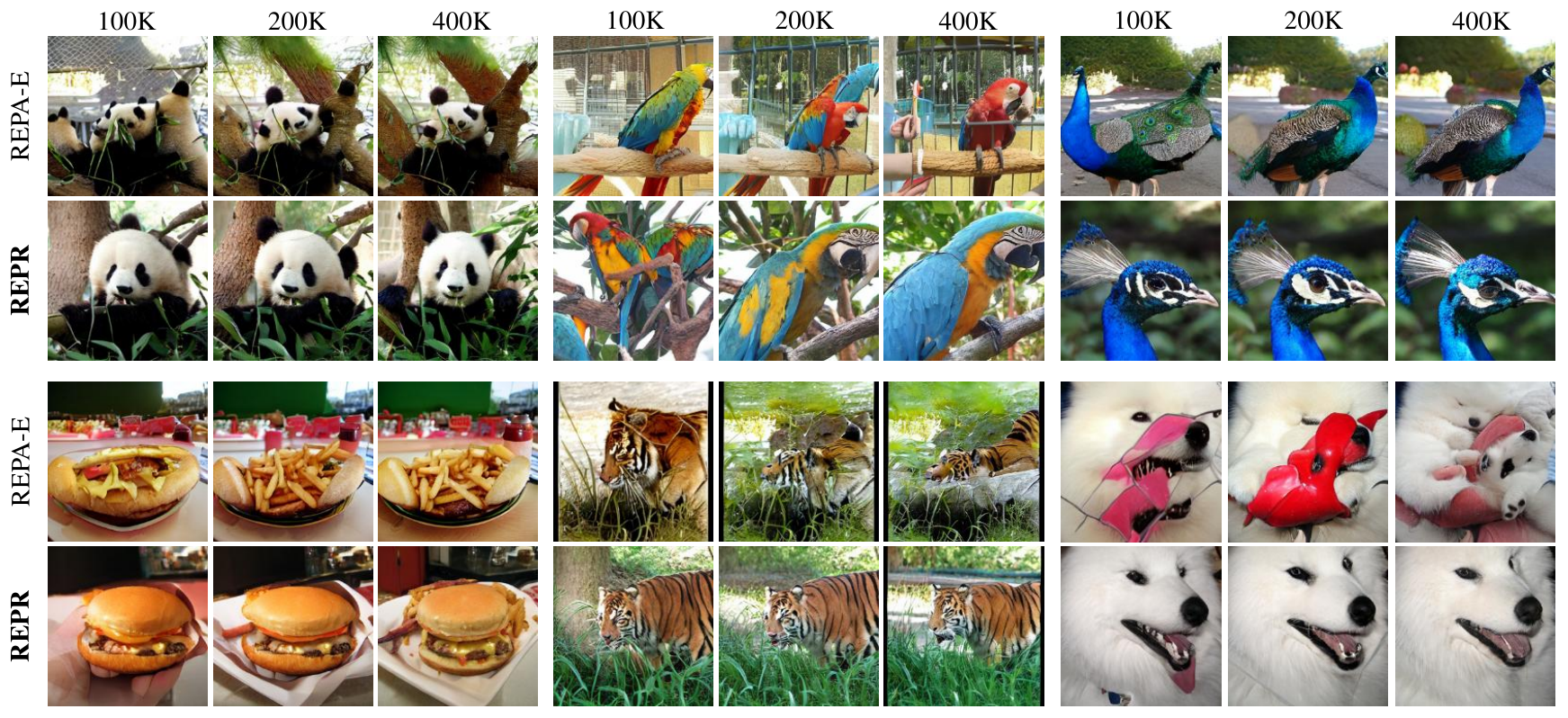}
	\caption{
		We compare the images generated by REPA-E and REPR during the end-to-end training with the first 400K iterations. Both models share the same noise, sampler, the number of the sampling steps, and neither uses classifer-free gudiance.
	}
	\label{fig:qualitative}
\end{figure*}

\subsection{Representation Alignment of Clean Predictions}
\label{sec:clean_prediction_alignment}

Representation reconstruction shapes the latent space through the autoencoder. Therefore, the encoded latent contains both the image content and semantic information. To achieve the semantic consistency, we extend semantic supervision to the denoising  through representation alignment of the predicted clean latent.

\textbf{Recovering the clean latent.}
We first recover an estimate of the clean latent from the velocity predicted by SiT. The predicted velocity provides an analytic estimate of the clean latent. Combining Eq.~\eqref{eq:interpolant} with the velocity parameterization gives
\begin{equation}
	\hat{z}_0
	=
	\frac{
		\dot{\sigma}_t z_t
		-
		\sigma_t v_{\theta}(z_t,t,c)
	}{
		\alpha_t\dot{\sigma}_t
		-
		\sigma_t\dot{\alpha}_t
	}.
	\label{eq:general_clean_prediction}
\end{equation}
For the linear interpolant, this expression can be reduced to
\begin{equation}
	\hat{z}_0
	=
	z_t - t\,v_{\theta}(z_t,t,c).
	\label{eq:linear_clean_prediction}
\end{equation}
The estimate is obtained directly from the existing velocity prediction and requires no additional prediction head. 

\textbf{Aligning predicted latent representations.}
A learnable projector $g_{\eta}$ maps the estimated clean latent to predicted patch representations $\tilde{y}=g_{\eta}(\hat{z}_0)\in\mathbb{R}^{N\times d}$. The projected representations follow the spatial correspondence of the visual encoder's feature grid. We supervise these representations using the same frozen teacher features $y=f(x)$ employed for representation reconstruction. The alignment objective can be formulated as:
\begin{equation}
	\mathcal{L}_{\mathrm{latent}}
	=
	-\mathbb{E}
	\left[
	\frac{1}{N}
	\sum_{i=1}^{N}
	\operatorname{sim}
	\left(
	\tilde{y}_i,
	y_i
	\right)
	\right].
	\label{eq:clean_prediction_alignment}
\end{equation}
This objective encourages the predicted clean latent to retain the semantic information. During SiT optimization, its gradient propagates through the velocity prediction head to the full transformer. It complements intermediate representation alignment by placing an explicit semantic constraint on the final denoising prediction.

\paragraph{Joint optimization.}
We jointly train the VAE and SiT through complementary reconstruction and alignment objectives. Following REPA-E, the diffusion loss updates only SiT, while semantic supervision also guides the autoencoder. The complete training pipeline of REPR is shown in Fig. \ref{fig:method_overview}. The overall training is performed in an end-to-end manner using the following loss:
\begin{equation}
	\begin{aligned}
	\mathcal{L} &= \mathcal{L}_\mathrm{repae} + \lambda_\mathrm{rec}\mathcal{L}_\mathrm{rec} + \lambda_\mathrm{latent}\mathcal{L}_\mathrm{latent}
	\end{aligned}
	\label{eq:training_objectives}
\end{equation}
where $\lambda_\mathrm{rec}$ and $\lambda_\mathrm{latent}$ are the positive coefficients control the contribution of each loss to the corresponding optimization objective.

\paragraph{REPR inference process.}
At inference, SiT transforms the Gaussian noise into a clean sample in the joint latent space. We reverse the latent normalization before decoding this sample with the VAE decoder. The RGB component of the decoder output is retained as the generated image.
\begin{figure*}[!t]
	\centering
	\includegraphics[width=1\textwidth]{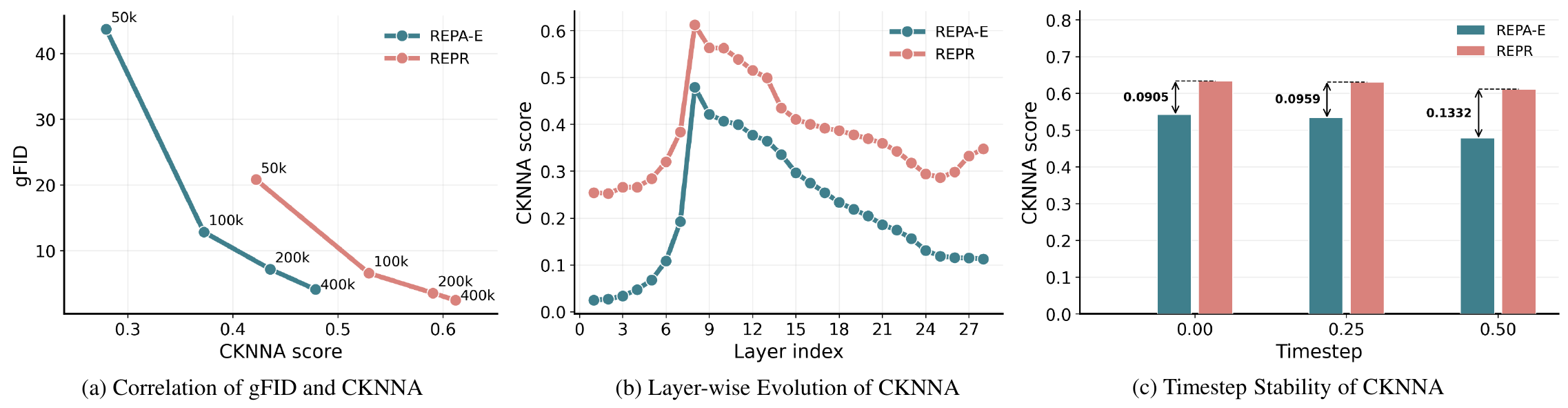}
	\caption{
		\textbf{Analysis of Discriminative Semantics.} (a) Correlation between CKNNA and gFID across training steps. REPR demonstrates superior discriminative semantic learning, achieving higher CKNNA scores alongside lower FID values compared to REPA-E. (b) Layer-wise CKNNA progression at 400K training steps (t=0.5). REPR consistently enhances CKNNA across all network layers, indicating robust discriminative semantics learning. (c) Timestep-wise CKNNA variation at 400K training. REPR improves semantic alignment uniformly across the evaluated noise levels, outperforming REPA-E at all timesteps.
	}
	\label{fig:sem_analyze}
\end{figure*}

\section{Experiments}

\subsection{Setup}
\paragraph{Implementation Details.}
We follow the same setup as REPA-E~\citep{leng2025repa} unless otherwise specified. Experiments are conducted on the ImageNet dataset~\citep{deng2009imagenet}, with all images are processed to 256 $\times$256 resolution via center cropping and resizing. 
We adopt SiT-XL/2~\citep{ma2024sit} as the generative backbone and initialize the autoencoder from the pretrained SD-VAE~\citep{9878449}. 
We introduce 256 learnable tokens with a feature dimension of 768. For representation alignment and reconstruction, we use DINOv2~\citep{oquab2024dinov} as the target visual encoder. We apply intermediate representation alignment at the eighth transformer block and normalize the VAE latents using a batch normalization layer without affine parameters. The representation reconstruction loss has a coefficient of $0.5$. The clean latent alignment use a coefficient of $0.5$ for updating SiT and $1.5$ for updating the VAE. We retain the pixel reconstruction, LPIPS, adversarial, and KL regularization objectives used in the VAE training recipe. The generative model predicts velocity along a linear interpolation path, with timesteps sampled uniformly. For optimization, we use AdamW with a constant learning rate of $1\times10^{-4}$, and a global batch size of 256. During training, we apply gradient clipping and Exponential Moving Average (EMA) to the generative model for stable optimization. All experiments are conducted on NVIDIA A100 GPUs.

\paragraph{Evaluation Protocol.}
For ImageNet generation, we adopt the ADM~\citep{dhariwal2021diffusion} evaluation pipeline. We generate 50K images with a class-balanced label distribution, comprising 50 images for each of the 1,000 categories.
We report Fréchet Inception Distance (gFID)~\cite{fid}, structural FID (sFID)~\cite{sfid}, Inception Score (IS)~\cite{is}, Precision (Prec.) and Recall (Rec.)~\cite{precrecall}. All generated images are evaluated at $256\times256$ resolution against the standard ImageNet reference statistics. Sampling uses the EMA model with a 250-step Euler-Maruyama SDE sampler.

\begingroup
\setlength{\tabcolsep}{5.75pt}
\begin{table}[t]
	\centering
	\small
	\footnotesize
	\caption{\textbf{REPR for Accelerated Generation Performance.} End-to-End training with REPR achieves significantly better performance while using fewer epochs. All results are w/o classifier-free guidance on ImageNet 256 $\times$ 256.}
	\begin{tabular}{lccccc}
		\toprule
		\textbf{Method} & \textbf{Tokenizer} & \textbf{Epochs} & \textbf{gFID}$\downarrow$ & \textbf{sFID}$\downarrow$ & \textbf{IS}$\uparrow$ \\
		\midrule
		\rowcolor{blue!8}\multicolumn{6}{c}{\textbf{Without End-to-End Tuning}} \\
		\midrule
		MaskDiT~\cite{zheng2024fast} & \multirow{4}{*}{SD-VAE} & 1600 & 5.69 & 10.34 & {177.9} \\
		DiT~\cite{peebles2023scalable} & & 1400 & 9.62 & 6.85 & 121.5 \\
		SiT~\cite{ma2024sit} & & 1400 & 8.61 & 6.32 & 131.7 \\
		FasterDiT~\cite{yao2024fasterdit} & & 400 & 7.91 & 5.45 & 131.3 \\
		\midrule
		\multirow{4}{*}{REPA~\cite{yu2025repa}} & \multirow{4}{*}{SD-VAE} & 20 & 19.40 & 6.06 & 67.4 \\
		& & 40 & 11.10 & 6.06 & 67.4 \\
		& & 80 & 7.90 & 5.06 & 122.6 \\
		& & 800 & 5.90 & 5.73 & 157.8 \\
		\midrule
		\multirow{3}{*}{REG~\cite{wu2026representation}} & \multirow{3}{*}{SD-VAE} & 20 & 8.9 & 5.5 & 125.3 \\
		& & 40 & 5.0 & 4.88 & 161.2 \\
		& & 80 & 3.4 & 4.87 & 184.1 \\
		\midrule
		\rowcolor{blue!8}\multicolumn{6}{c}{\textbf{With End-to-End Tuning}} \\
		\midrule
		\multirow{3}{*}{{REPA-E~\cite{leng2025repa}}} & \multirow{3}{*}{SD-VAE$^\star$} & 20 & 12.83 & 5.04 & 88.8 \\
		& & 40 & 7.17 & {4.39} & 123.7 \\
		& & 80 & {4.07} & {4.60} & {161.8} \\
		\midrule
		\multirow{3}{*}{\textbf{REPR}} & \multirow{3}{*}{SD-VAE$^\star$} & 20 & 6.55 & 5.35 & 125.5 \\
		& & 40 & 3.54 & 4.48 & 167.7 \\
		& & 80 & \textbf{2.76} & \textbf{4.39} & \textbf{187.5} \\
		\bottomrule
	\end{tabular}
	\label{tab:system-level-comparison}
\end{table}
\endgroup

\begin{table*}[t]
	\vskip -0.1in
	\scriptsize 
	\centering
	\fontsize{8}{10}\selectfont
	\caption{\textbf{System-Level comparison on ImageNet 256$\times$256 conditional and unconditional generation.}}
	\setlength{\tabcolsep}{3.25mm}{
		\begin{tabular}{l cc cccc cccc}
			\toprule
			\multirow{2}{*}{Method} & \multirow{2}{*}{\makecell{Epochs}} & \multirow{2}{*}{\#Params} & \multicolumn{4}{c}{W/o guidance} & \multicolumn{4}{c}{W/ guidance} \\
			\cmidrule(lr){4-7} \cmidrule(lr){8-11}
			& & & gFID$\downarrow$ & IS$\uparrow$ & Prec.$\uparrow$ & Rec.$\uparrow$ & gFID$\downarrow$ & IS$\uparrow$ & Prec.$\uparrow$ & Rec.$\uparrow$ \\
			\midrule
			\multicolumn{11}{l}{\textit{Pixel Space}} \\
			\arrayrulecolor{black!30}\midrule
			ADM~\citep{dhariwal2021diffusion} &  400  &  554M  & 10.94 &  101.0 & 0.69 & 0.63 & 3.94 & 215.8 & \textbf{0.83} & 0.53\\
			RIN~\citep{jabri2022scalable} &  480  &  410M & 3.42  & 182.0  &  -   &  -   &  -   &   -    &  -   &  -  \\
			PixelFlow~\citep{chen2025pixelflow} & 320 & 677M &  - & -   &   -  &  -   & 1.98 & 282.1 & 0.81 & 0.60 \\
			PixNerd~\citep{wang2026pixnerd} & 160 & 700M &  -   &  -       &  - &  -  &  2.15 & 297.0 & 0.79 & 0.59 \\
			SiD2~\citep{hoogeboom2025simpler} &  1280   &   -   & -   &  - &  -   &  -   &  \textbf{1.38}   &   -    &  -   &  - \\
			TARFlow~\citep{zhai2024normalizing} & 320 & 1.4B & -  & - & - & - & 4.69 & - & - & - \\
			JetFormer~\citep{tschannen2025jetformer} & 500 & 2.8B  & - & - & - & -  & 6.64 & - & 0.69 & 0.56 \\
			FARMER~\citep{zheng2026farmer} & 320 & 1.9B &  - & - & - & - & 3.60 & 269.2 & 0.81 & 0.51\\
			JiT~\citep{li2026back} & 600 & 2B &  - & - & - & - & 1.82 & 292.6 & 0.79 & 0.62\\
			PixelDiT~\citep{yu2026pixeldit} & 320 & 797M & - & - & - & - & 1.61 & 292.7 & 0.78 & \textbf{0.64} \\
			DeCo~\citep{ma2026deco} & 600 & 682M & - & - & - & - & 1.69 & \textbf{304.0} & 0.79 & 0.63 \\
			\arrayrulecolor{black}\midrule
			\multicolumn{11}{l}{\textit{Latent Diffusion}} \\
			\arrayrulecolor{black!30}\midrule
			DiT~\citep{peebles2023scalable} & 1400 & 675M &  9.62 & 121.5 & 0.67 & 0.67 & 2.27 & 278.2 & \textbf{0.83} & 0.57 \\
			MaskDiT~\citep{zheng2024fast} & 1600 & 675M &  5.69 & 177.9 & 0.74 & 0.60 & 2.28 & 276.6 & 0.80 & 0.61 \\
			SiT~\citep{ma2024sit} & 1400 & 675M &  8.61 & 131.7 & 0.68 & 0.67 & 2.06 & 270.3 & 0.82 & 0.59 \\
			MDTv2~\citep{gao2023mdtv2} & 1080 & 675M &  - & - & - & - & 1.58 & \textbf{314.7} & 0.79 & 0.65 \\
			DDT~\citep{wang2026ddt} & 400 & 675M &  6.27 & 154.7 & 0.68 & \textbf{0.69} & \textbf{1.26} & 310.6 & 0.79 & 0.65\\
			REPA~\citep{yu2025repa} & 800 & 675M &  5.78 & 158.3 & 0.70 & 0.68 & 1.29 & 306.3 & 0.79 & 0.64 \\
			VA-VAE~\citep{yao2025reconstruction} & 800 & 675M &  2.17 & 205.6 & \textbf{0.77} & 0.65 & 1.35 & 295.3 & 0.79 & 0.65 \\
			REG~\citep{wu2026representation} & 800 & 675M &  \textbf{1.8} & \textbf{230.8} & \textbf{0.77} & 0.66 & 1.36 & 299.4 & 0.77 & \textbf{0.66} \\
			\arrayrulecolor{black}\midrule
			\multicolumn{11}{l}{\textit{End-to-End Generative models}} \\
			\arrayrulecolor{black!30}\midrule
			REPA-E~\citep{leng2025repa}  & 80 & 675M &  3.46 & 159.8 & 0.77 & 0.63 & 1.67 & 266.3  & \textbf{0.80} & 0.63 \\
			REPA-E~\citep{leng2025repa}  & 800 & 675M &  1.83 & 217.3 & 0.77 & \textbf{0.66} & 1.26 & \textbf{314.9}  & 0.79 & \textbf{0.66} \\
			\rowcolor{blue!8}\textbf{REPR} & 80 & 675M & 2.48 & 191.1 & \textbf{0.80} & 0.60 & 1.42 & 241.5 & \textbf{0.80} & 0.62 \\
			\rowcolor{blue!8}\textbf{REPR} & 480 & 675M & 1.76	& 221.5	& \textbf{0.80} & 0.62 & 1.22 & 262.5 & 0.79	&0.64 \\
			\rowcolor{blue!8}\textbf{REPR} & 800 & 675M & \textbf{1.67}	& \textbf{227.2}	& 0.79	& 0.63 & \textbf{1.18} & 270.9 & 0.79	&0.65 \\
			\arrayrulecolor{black}\bottomrule
		\end{tabular}
	}
	\label{tab:imagenet256_sota}
	 \vspace{-0.3cm}
\end{table*}

\subsection{Improving the Performance of Generative Model}
We first analyze the impact of end-to-end tuning using REPR for improving generation performance and speed when training latent diffusion models.

\textbf{Quantitative Evaluation.}
As shown in Tab.~\ref{tab:system-level-comparison}, we compare REPR with existing latent diffusion methods on ImageNet $256\times256$. We adopt SiT-XL/2 as the generative backbone and evaluate performance without classifier-free guidance.
Compared with REPA-E~\citep{leng2025repa}, REPR consistently reduces gFID from $12.83 \rightarrow 6.55$ at $20$ epochs, $7.17 \rightarrow 3.54$ at $40$ epochs, and $4.07 \rightarrow 2.76$ at $80$ epochs. Notably, REPR reaches a gFID of $3.54$ after only $40$ epochs, surpassing REPA~\citep{yu2025repa} trained for $800$ epochs with $20\times$ fewer training epochs. The learning curves in Fig.~\ref{fig:intro}(d) further show that REPR reaches the respective reference gFID of vanilla SiT and REPA using approximately $80\times$ and $35\times$ fewer training steps. At $80$ epochs, REPR achieves a gFID of $2.76$, improving over both REPA-E and REG~\citep{wu2026representation}. The improvement over REPA-E also extends to sFID and IS.

Tab.~\ref{tab:imagenet256_sota} extends the comparison to a broader range of generative models. Following REPA-E, we freeze the VAE obtained from end-to-end tuning and train SiT with denoising and representation alignment losses. At $80$ epochs, REPR improves over REPA-E, reducing gFID from $3.46$ to $2.48$ without guidance and from $1.67$ to $1.42$ with guidance. The unguided improvement is accompanied by an increase in IS from $159.8$ to $191.1$. At $480$ epochs, REPR achieves gFID scores of $1.76$ and $1.22$ without and with guidance, respectively, outperforming REPA-E trained for $800$ epochs. Further training to $800$ epochs reduces these scores to $1.67$ and $1.18$, respectively, indicating continued benefits from a larger training epochs. These comparisons show that the benefits of REPR extend to training with a frozen VAE, supporting improved generation quality across the evaluated training epochs.

\textbf{Qualitative Evaluation.}
Fig.~\ref{fig:qualitative} provides qualitative results between REPR and REPA-E at $100$K, $200$K, and $400$K training iterations. We visualize denoising outputs from noise-corrupted image latents under the same class labels and sampling settings. In the reported examples, REPR produces more distinct facial features, finer fur and feather textures, with visible improvements already at early training checkpoints. At $400$K iterations, REPR continues to produce more detailed object appearances than REPA-E. These visual observations complement the quantitative results, showing that the gains from REPR are reflected in perceptual quality.

\textbf{Analysis of Semantic Representations.}
We further compare the semantics of representation learned by REPR and REPA-E using Centered Kernel Nearest-Neighbor Alignment (CKNNA) score.
Fig.~\ref{fig:sem_analyze}(a) shows that REPR achieves higher CKNNA scores together with lower gFID at the same training iteration. This trend suggests that improved semantic alignment is associated with better generation performance. To evaluate how these differences extend across the diffusion model, Fig.~\ref{fig:sem_analyze}(b) reports layer-wise CKNNA at $400$K training steps with $t=0.5$. Both methods reach their highest alignment near the eighth layer, where intermediate representation alignment is applied. However, the CKNNA score of REPA-E decreases substantially in subsequent layers, whereas REPR maintains stronger alignment throughout the network. This suggests that the semantic benefits of REPR extend beyond the explicitly aligned intermediate layer and persist toward the denoising output. Fig.~\ref{fig:sem_analyze}(c) further examines alignment at different noise levels. REPR maintains higher CKNNA scores at all evaluated timesteps, with the absolute improvement increasing from $0.0905$ at $t=0$ to $0.1332$ at $t=0.5$.
Its alignment also decreases less as the noise level increases, indicating greater robustness of the learned semantic representations to input corruption. In summary, these observations suggest that REPR preserves stronger semantic alignment across network depth and noise levels, consistent with our motivation to extend semantic supervision beyond intermediate diffusion features.

\subsection{Ablation Studies}
We next investigate the generalization of REPR across different training configurations.
Specifically, we evaluate the roles of representation reconstruction and clean prediction alignment, followed by variations in diffusion model size, representation encoder, and VAE initialization.
We primarily compare against REPA-E to assess the advantages of REPR.

\textbf{Ablation on design components.}
We evaluate the effect of two objectives introduced in REPR as shown in Tab.~\ref{tab:ablation}. Removing representation reconstruction $\mathcal{L}_{\mathrm{rec}}$, increases gFID from $6.55$ to $10.6$ and reduces IS from $125.5$ to $99.2$. This supports the benefit of explicitly training the autoencoder to recover pretrained visual representations.
Similarly, removing clean prediction alignment $\mathcal{L}_{\mathrm{clean}}$, increases gFID to $9.3$ and reduces IS to $102.1$, indicating that supervising the estimated clean latent provides useful guidance beyond intermediate feature alignment.
Both objectives contribute to the generation performance of the full model. Their combination achieves the strongest result, improving gFID from $12.8$ to $6.55$, IS from $88.8$ to $125.5$, and precision from $0.71$ to $0.79$. These results support our design of jointly supervising semantic recovery through the autoencoder and semantic prediction by the diffusion model.

\begin{table}[t]
	\centering
	\footnotesize
	\caption{\textbf{Ablation Study on Role of Different Components.}}
	\vskip -0.1in
	\setlength{\tabcolsep}{2.2mm}{
		\begin{tabular}{lccccc}
			\toprule
			\textbf{Component} & \textbf{gFID}$\downarrow$ & \textbf{sFID}$\downarrow$ & \textbf{IS}$\uparrow$ & \textbf{Prec.}$\uparrow$ & \textbf{Rec.}$\uparrow$ \\
			\midrule
			REPA-E & 12.8 & 5.04 & 88.8 & 0.71 & 0.58 \\
			w/o $\mathcal{L}_\mathrm{rec}$ & 10.6 & 5.3 & 99.2 & 0.75 & 0.55 \\
			\rowcolor{orange!0} w/o $\mathcal{L}_\mathrm{latent}$ & 9.3 & \textbf{4.85} & 102.1 & 0.75 & \textbf{0.59} \\
			\rowcolor{orange!10} \textbf{REPR} & \textbf{6.55} & 5.35 & \textbf{125.5} & \textbf{0.79} & {0.55} \\
			\bottomrule
		\end{tabular}
	}
	\label{tab:ablation}
\end{table}

\begin{table}[t]
	\centering
	\footnotesize
	\caption{\textbf{Variation in Model-Scale}. REPR imporves substantial performance across all model-scales.
	}
	\vskip -0.1in
	\setlength{\tabcolsep}{2.2mm}{
		\begin{tabular}{lccccc}
			\toprule
			\textbf{Diff. Model} & \textbf{gFID}$\downarrow$ & \textbf{sFID}$\downarrow$ & \textbf{IS}$\uparrow$ & \textbf{Prec.}$\uparrow$ & \textbf{Rec.}$\uparrow$ \\
			\midrule
			SiT-B (130M) & 49.5 & 7.00 & 27.5 & 0.46 & \textbf{0.59} \\
			{+REPA-E} & {34.8} & {6.31} & {39.1} & {0.57} & \textbf{0.59} \\
			\rowcolor{red!8} {+REPR} & \textbf{17.9} & \textbf{5.72} & \textbf{65.7} & \textbf{0.69} & 0.56 \\
			\midrule
			SiT-L (458M) & 24.1 & 6.25 & 55.7 & 0.62 & \textbf{0.60} \\
			{+REPA-E} & {16.3} & \textbf{5.69} & {75.0} & {0.68}& \textbf{0.60} \\
			\rowcolor{red!8} {+REPR} & \textbf{8.2} & {5.99} & \textbf{113.7} & \textbf{0.76} & 0.56 \\
			\midrule
			SiT-XL (675M) & 19.4 & 6.06 & 67.4 & 0.64 & \textbf{0.61} \\
			{+REPA-E} & {12.8} & \textbf{5.04} & {88.8} & {0.71} & 0.58 \\
			\rowcolor{red!8} {+REPR} & \textbf{6.6} & {5.35} & \textbf{125.5} & \textbf{0.79} & 0.55 \\
			\midrule
		\end{tabular}
	}
	\label{tab:different_size}
\end{table}

\textbf{Impact of Model Size.}
Tab.~\ref{tab:different_size} evaluates REPR with different scales of the diffusion model at $100$K training steps. REPR consistently improves over REPA-E, reducing gFID from $34.8 \rightarrow 17.9$ for SiT-B, $16.3 \rightarrow 8.2$ for SiT-L, and $12.8 \rightarrow 6.6$ for SiT-XL. These correspond to relative reductions of approximately $48\%$--$50\%$ across all three scales. Notably, SiT-L trained with REPR achieves a lower gFID than SiT-XL trained with REPA-E, despite using a smaller diffusion backbone ($458$M vs.\ $675$M). Meanwhile, increasing the scale of backbone within REPR further improves gFID from $17.9$ to $8.2$ and $6.6$. These observations show that REPR benefits both smaller and larger models while retaining the gains from scaling diffusion model capacity.

\textbf{Variation in Representation Encoder.}
Tab.~\ref{tab:different_repr} further evaluates different choices of pretrained representation encoder with SiT-L at $100$K training steps. REPR improves gFID over REPA-E with each evaluated encoder, although the magnitude of the improvement varies. With I-JEPA-H, gFID decreases from $16.5$ to $12.6$, accompanied by an increase in IS from $73.6$ to $85.4$. With CLIP-L, the gFID improvement is more modest, while sFID improves from $6.44$ to $5.37$. DINOv2 provides stronger results under the evaluated setting. REPR achieves a gFID of $8.2$ with DINOv2-B and reduces gFID from $16.0$ to $9.6$ with DINOv2-L. Overall, the consistent gFID improvements demonstrate that REPR can benefit from different pretrained representations.

\textbf{Variation in VAE.}
Tab.~\ref{tab:different_vae} evaluates whether the benefits of REPR extend across different VAE initializations with SiT-L at $100$K training steps. REPR with SD-VAE reduces gFID from $16.3$ to $8.2$, improves IS from $75.0$ to $113.7$, and increases precision from $0.68$ to $0.76$. The improvement also holds with VA-VAE, where gFID decreases from $11.1$ to $7.8$, IS increases from $88.8$ to $119.7$, and precision improves from $0.72$ to $0.77$. Although VA-VAE already provides a stronger REPA-E baseline than SD-VAE, REPR further reduces its gFID by approximately $29.7\%$. This indicates that the proposed objectives remain beneficial when starting from an autoencoder that already supports stronger generation performance. The results demonstrate that the effectiveness of REPR is not restricted to the specific initialization.

\begin{table}[t]
	\centering
	\footnotesize
	\caption{\textbf{Variation in Representation Encoder.} REPR yields consistent performance improvements across different choices for the representation encoder.
	}
	\vskip -0.1in
	\setlength{\tabcolsep}{2.2mm}{
		\begin{tabular}{lcccccc}
			\toprule
			\textbf{Target Repr.} & \textbf{gFID}$\downarrow$ & \textbf{sFID}$\downarrow$ & \textbf{IS}$\uparrow$ & \textbf{Prec.}$\uparrow$ & \textbf{Rec.}$\uparrow$ \\
			\midrule
			I-JEPA-H~\cite{assran2023self} & 23.0 & 5.81 & 60.3 & 0.62 & \textbf{0.60} \\
			{+REPA-E} & {16.5} & \textbf{5.18} & {73.6} & {0.68} & \textbf{0.60} \\
			\rowcolor{yellow!10}{+REPR} & \textbf{12.6} & {5.44} & \textbf{85.4} & \textbf{0.73} & {0.57} \\
			\midrule
			CLIP-L~\cite{radford2021learning} & 29.2 & {5.98} & 46.4 & 0.59 & \textbf{0.61} \\
			{+REPA-E} & {23.4} & 6.44 & {57.1} & {0.62} & 0.60 \\
			\rowcolor{yellow!10}{+REPR} & \textbf{21.9} & \textbf{5.37} & \textbf{57.5} & \textbf{0.67} & {0.57} \\
			\midrule
			DINOv2-B~\cite{oquab2024dinov} & 24.1 & 6.25 & 55.7 & 0.62 & \textbf{0.60} \\
			{+REPA-E} & {16.3} & \textbf{5.69} & {75.0} & {0.68}& \textbf{0.60} \\
			\rowcolor{yellow!10}{+REPR} & \textbf{8.2} & {5.99} & \textbf{113.7} & \textbf{0.76} & {0.56} \\
			\midrule
			DINOv2-L~\cite{oquab2024dinov} & 23.3 & 5.89 & 59.9 & 0.61 & \textbf{0.60} \\
			{+REPA-E} & {16.0} & {5.59 }& {77.7} & {0.68} & 0.58 \\
			\rowcolor{yellow!10}{+REPR} & \textbf{9.6} & \textbf{4.90} & \textbf{104.3} & \textbf{0.76} & {0.56} \\
			\bottomrule
		\end{tabular}
	}
	\label{tab:different_repr}
\end{table}

\begin{table}[t]
	\centering
	\footnotesize
	\caption{\textbf{Variation in VAE Architecture.} REPR improves generation-performance across different choices for the VAE. 
	}
	\vskip -0.1in
	\setlength{\tabcolsep}{2.2mm}{
		\begin{tabular}{lccccc}
			\toprule
			\textbf{Autoencoder} & \textbf{gFID}$\downarrow$ & \textbf{sFID}$\downarrow$ & \textbf{IS}$\uparrow$ & \textbf{Prec.}$\uparrow$ & \textbf{Rec.}$\uparrow$ \\
			\midrule
			SD-VAE~\cite{9878449} & 24.1 & 6.25 & 55.7 & 0.62 & \textbf{0.60} \\
			{+REPA-E} & {16.3} & \textbf{5.69} & {75.0} & {0.68} & \textbf{0.60} \\
			\rowcolor{blue!8}{+REPR} & \textbf{8.2} & {5.99} & \textbf{113.7} & \textbf{0.76} & {0.56} \\
			\midrule
			VA-VAE~\cite{yao2025reconstruction} & 12.8 & 6.47 & 83.8 & 0.71 & 0.58 \\
			{+REPA-E} & {11.1} & \textbf{5.31} & {88.8} & {0.72} & \textbf{0.61} \\
			\rowcolor{blue!8}{+REPR} & \textbf{7.8} & {6.65} & \textbf{119.7} & \textbf{0.77} & {0.56} \\
			\bottomrule
		\end{tabular}
	}
	\label{tab:different_vae}
\end{table}

\section{Conclusion}
In this work, we explored how semantic representations can support end-to-end trianing across the latent diffusion pipeline. We proposed REPR, a framework that established semantic supervision across autoencoding and denoising through representation reconstruction and clean latent alignment.
REPR jointly encoded learnable tokens with input images and trains the VAE to reconstruct both images and semantic representations, encouraging the latent to retain semantic information. REPR further aligned the features of the clean latent estimated from the diffusion model with the same pretrained representations. Experiments on ImageNet demonstrated improved generation quality and training efficiency.
The benefits also persisted when the learned VAE was frozen for subsequent diffusion training.
These findings highlight the value of introducing semantic representations as guidance for both reconstruction and denoising, providing an effective approach to jointly training autoencoders and diffusion models.
However, the improvements in gFID and precision are not consistently accompanied by higher recall. Future work could investigate how to better balance semantic fidelity and sample diversity.
{
    \small
    \bibliographystyle{ieeenat_fullname}
    \bibliography{main}

@String(CVPR= {IEEE Conf. Comput. Vis. Pattern Recog.})

@String(ICCV= {Int. Conf. Comput. Vis.})

@String(ECCV= {Eur. Conf. Comput. Vis.})

@String(ICLR = {Int. Conf. Learn. Represent.})

@String(AAAI = {AAAI})

@String(CVPR  = {CVPR})

@String(ICCV  = {ICCV})

@String(ECCV  = {ECCV})

@String(ICLR  = {ICLR})

@INPROCEEDINGS {9878449,
	author = { Rombach, Robin and Blattmann, Andreas and Lorenz, Dominik and Esser, Patrick and Ommer, Bjorn },
	booktitle = {IEEE/CVF Conference on Computer Vision and Pattern Recognition (CVPR) },
	title = { High-Resolution Image Synthesis with Latent Diffusion Models },
	year = {2022},
	pages = {10674-10685},
}

@article{kingma2013auto,
	title={Auto-encoding variational bayes},
	author={Kingma, Diederik P and Welling, Max},
	journal={arXiv preprint arXiv:1312.6114},
	year={2013}
}

@inproceedings{peebles2023scalable,
	title={Scalable diffusion models with transformers},
	author={Peebles, William and Xie, Saining},
	booktitle={IEEE/CVF International Conference on Computer Vision (ICCV)},
	pages={4172--4182},
	year={2023},
}

@inproceedings{ma2024sit,
	title={Sit: Exploring flow and diffusion-based generative models with scalable interpolant transformers},
	author={Ma, Nanye and Goldstein, Mark and Albergo, Michael S and Boffi, Nicholas M and Vanden-Eijnden, Eric and Xie, Saining},
	booktitle={European Conference on Computer Vision (ECCV)},
	pages={23--40},
	year={2024},
}

@inproceedings{yao2025reconstruction,
	title={Reconstruction vs. generation: Taming optimization dilemma in latent diffusion models},
	author={Yao, Jingfeng and Yang, Bin and Wang, Xinggang},
	booktitle={IEEE/CVF Conference on Computer Vision and Pattern Recognition (CVPR)},
	pages={15703--15712},
	year={2025},
}

@inproceedings{chen2025masked,
	title={Masked autoencoders are effective tokenizers for diffusion models},
	author={Chen, Hao and Han, Yujin and Chen, Fangyi and Li, Xiang and Wang, Yidong and Wang, Jindong and Wang, Ze and Liu, Zicheng and Zou, Difan and Raj, Bhiksha},
	booktitle={International Conference on Machine Learning (ICML)},
	year={2025}
}

@inproceedings{zheng2026diffusion,
	title={Diffusion transformers with representation autoencoders},
	author={Zheng, Boyang and Ma, Nanye and Tong, Shengbang and Xie, Saining},
	booktitle={International Conference on Learning Representations (ICLR)},
	pages={35791--35820},
	year={2026}
}

@inproceedings{shi2026latent,
	title={Latent diffusion model without variational autoencoder},
	author={Shi, Minglei and Wang, Haolin and Zheng, Wenzhao and Yuan, Ziyang and Wu, Xiaoshi and Wang, Xintao and Wan, Pengfei and Zhou, Jie and Lu, Jiwen},
	booktitle={International Conference on Learning Representations (ICLR)},
	pages={154506--154537},
	year={2026}
}

@article{wu2026representation,
	title={Representation entanglement for generation: Training diffusion transformers is much easier than you think},
	author={Wu, Ge and Zhang, Shen and Shi, Ruijing and Gao, Shanghua and Chen, Zhenyuan and Wang, Lei and Chen, Zhaowei and Gao, Hongcheng and Tang, Yao and Cheng, Ming-Ming and others},
	journal={Advances in Neural Information Processing Systems (NeurIPS)},
	pages={7714--7743},
	year={2026}
}

@inproceedings{yu2025repa,
	title={Representation Alignment for Generation: Training Diffusion Transformers Is Easier Than You Think},
	author={Sihyun Yu and Sangkyung Kwak and Huiwon Jang and Jongheon Jeong and Jonathan Huang and Jinwoo Shin and Saining Xie},
	year={2025},
	booktitle={International Conference on Learning Representations (ICLR)},
}

@article{wang2025repa,
	title={Repa works until it doesn’t: Early-stopped, holistic alignment supercharges diffusion training},
	author={Wang, Ziqiao and Zhao, Wangbo and Zhou, Yuhao and Li, Zekai and Liang, Zhiyuan and Shi, Mingjia and Zhao, Xuanlei and Zhou, Pengfei and Zhang, Kaipeng and Wang, Zhangyang and others},
	journal={Advances in Neural Information Processing Systems (NeurIPS)},
	pages={136854--136887},
	year={2025}
}

@inproceedings{
	kouzelis2025boosting,
	title={Boosting Generative Image Modeling via Joint Image-Feature Synthesis},
	author={Theodoros Kouzelis and Efstathios Karypidis and Ioannis Kakogeorgiou and Spyros Gidaris and Nikos Komodakis},
	booktitle={Advances in Neural Information Processing Systems (NeurIPS)},
	year={2025},
}

@inproceedings{singh2026matters,
	title={What matters for representation alignment: Global information or spatial structure?},
	author={Singh, Jaskirat and Leng, Xingjian and Wu, Zongze and Zheng, Liang and Zhang, Richard and Shechtman, Eli and Xie, Saining},
	booktitle={International Conference on Learning Representations (ICLR)},
	year={2026}
}

@inproceedings{kouzelis2026coevolving,
	title={Coevolving Representations in Joint Image-Feature Diffusion},
	author={Kouzelis, Theodoros and Gidaris, Spyros and Komodakis, Nikos},
	booktitle={European Conference on Computer Vision (ECCV)},
	pages={374--391},
	year={2026},
}

@inproceedings{chen2026aligning,
	title={Aligning visual foundation encoders to tokenizers for diffusion models},
	author={Chen, Bowei and Bi, Sai and Tan, Hao and Zhang, He and Zhang, Tianyuan and Li, Zhengqi and Xiong, Yuanjun and Zhang, Jianming and Zhang, Kai},
	booktitle={International Conference on Learning Representations (ICLR)},
	pages={122493--122531},
	year={2026}
}

@inproceedings{pan2026semantics,
	title={Semantics lead the way: Harmonizing semantic and texture modeling with asynchronous latent diffusion},
	author={Pan, Yueming and Feng, Ruoyu and Dai, Qi and Wang, Yuqi and Lin, Wenfeng and Guo, Mingyu and Luo, Chong and Zheng, Nanning},
	booktitle={Proceedings of the IEEE/CVF Conference on Computer Vision and Pattern Recognition},
	pages={43664--43674},
	year={2026}
}

@inproceedings{petsangourakis2026reglue,
	title={Reglue your latents with global and local semantics for entangled diffusion},
	author={Petsangourakis, Giorgos and Sgouropoulos, Christos and Psomas, Bill and Giannakopoulos, Theodoros and Sfikas, Giorgos and Kakogeorgiou, Ioannis},
	booktitle={European Conference on Computer Vision (ECCV)},
	pages={444--463},
	year={2026},
}

@inproceedings{jiang2026representation,
	title={Representation alignment for diffusion transformers without external components},
	author={Jiang, Dengyang and Wang, Mengmeng and Li, Liuzhuozheng and Zhang, Lei and Wang, Haoyu and Wei, Wei and Dai, Guang and Zhang, Yanning and Wang, Jingdong},
	booktitle={International Conference on Learning Representations (ICLR)},
	year={2026}
}

@article{wang2026sra,
	title={SRA 2: Variational Autoencoder Self-Representation Alignment for Efficient Diffusion Training},
	author={Wang, Mengmeng and Jiang, Dengyang and Li, Liuzhuozheng and Lin, Yucheng and Shen, Guojiang and Kong, Xiangjie and Liu, Yong and Dai, Guang and Wang, Jingdong},
	journal={IEEE/CVF Conference on Computer Vision and Pattern Recognition (CVPR)},
	year={2026}
}

@article{razavi2026representation,
	title={Representation Conditioning for Generation}, 
	author={Saeed Razavi and Xingjian Leng and Liang Zheng},
	year={2026},
	journal={arXiv preprint arXiv:2610.20608},
}

@article{tong2026scaling,
	title={Scaling text-to-image diffusion transformers with representation autoencoders},
	author={Tong, Shengbang and Zheng, Boyang and Wang, Ziteng and Tang, Bingda and Ma, Nanye and Brown, Ellis and Yang, Jihan and Fergus, Rob and LeCun, Yann and Xie, Saining},
	journal={arXiv preprint arXiv:2601.16208},
	year={2026}
}

@inproceedings{leng2025repa,
	title={Repa-e: Unlocking vae for end-to-end tuning with latent diffusion transformers},
	author={Leng, Xingjian and Singh, Jaskirat and Hou, Yunzhong and Xing, Zhenchang and Xie, Saining and Zheng, Liang},
	booktitle={IEEE/CVF International Conference on Computer Vision (ICCV)},
	pages={18262--18272},
	year={2025},
}

@article{vahdat2021score,
	title={Score-based generative modeling in latent space},
	author={Vahdat, Arash and Kreis, Karsten and Kautz, Jan},
	journal={Advances in Neural Information Processing Systems (NeurIPS)},
	pages={11287--11302},
	year={2021}
}

@inproceedings{zhang2026speediff,
	title={SpeeDiff: Scalable Pixel-Anchored End-to-End Latent Diffusion Model},
	author={Zhang, Bingliang and Chu, Wenda and Li, Yizhuo and Yang, Linjie and Yue, Yisong and Bouman, Katherine and Song, Yang and Guo, Qiushan},
	booktitle={IEEE/CVF Conference on Computer Vision and Pattern Recognition (CVPR)},
	pages={35893--35903},
	year={2026}
}

@article{zheng2026genfirst,
	title={GenFirst: Generation Before Reconstruction for Stable End-to-End Latent Generative Modeling},
	author={Zheng, Guangting and Zhang, Yiyuan and Yang, Tao and Chen, Yunpeng and Zhu, Rui and Deng, Jiajun and Zhang, Yanyong},
	journal={arXiv preprint arXiv:2608.29335},
	year={2026}
}

@inproceedings{tschannen2025jetformer,
	title={Jetformer: An autoregressive generative model of raw images and text},
	author={Tschannen, Michael and Susano Pinto, Andr{\'e} and Kolesnikov, Alexander},
	booktitle={International Conference on Learning Representations (ICLR)},
	pages={85995--86016},
	year={2025}
}

@inproceedings{zheng2026farmer,
	title={Farmer: Flow autoregressive transformer over pixels},
	author={Zheng, Guangting and Zhao, Qinyu and Yang, Tao and Xiao, Fei and Lin, Zhijie and Wu, Jie and Deng, Jiajun and Zhang, Yanyong and Zhu, Rui},
	booktitle={IEEE/CVF Conference on Computer Vision and Pattern Recognition (CVPR)},
	pages={25730--25741},
	year={2026}
}

@inproceedings{chen2026mimflow,
	title={MIMFlow: Integrating Masked Image Modeling with Normalizing Flows for End-to-End Image Generation},
	author={Chen, Yang and Xu, Xiaowei and Wang, Shuai and Zhang, Xinwen and Guo, Qiushi and Ge, Tiezheng and Wang, Limin},
	booktitle={European Conference on Computer Vision (ECCV)},
	pages={329--347},
	year={2026},
}

@inproceedings{deng2009imagenet,
	title={Imagenet: A large-scale hierarchical image database},
	author={Deng, Jia and Dong, Wei and Socher, Richard and Li, Li-Jia and Li, Kai and Fei-Fei, Li},
	booktitle={IEEE/CVF Conference on Computer Vision and Pattern Recognition (CVPR)},
	pages={248--255},
	year={2009},
}

@article{
	oquab2024dinov,
	title={{DINO}v2: Learning Robust Visual Features without Supervision},
	author={Maxime Oquab and Timoth{\'e}e Darcet and Th{\'e}o Moutakanni and Huy V. Vo and Marc Szafraniec and Vasil Khalidov and Pierre Fernandez and Daniel HAZIZA and Francisco Massa and Alaaeldin El-Nouby and Mido Assran and Nicolas Ballas and Wojciech Galuba and Russell Howes and Po-Yao Huang and Shang-Wen Li and Ishan Misra and Michael Rabbat and Vasu Sharma and Gabriel Synnaeve and Hu Xu and Herve Jegou and Julien Mairal and Patrick Labatut and Armand Joulin and Piotr Bojanowski},
	journal={Transactions on Machine Learning Research},
	issn={2835-8856},
	year={2024},
}

@article{dhariwal2021diffusion,
	title={Diffusion models beat gans on image synthesis},
	author={Dhariwal, Prafulla and Nichol, Alexander},
	journal={Advances in neural information processing systems},
	volume={34},
	pages={8780--8794},
	year={2021}
}

@article{fid,
	title={Gans trained by a two time-scale update rule converge to a local nash equilibrium},
	author={Heusel, Martin and Ramsauer, Hubert and Unterthiner, Thomas and Nessler, Bernhard and Hochreiter, Sepp},
	journal={Advances in neural information processing systems},
	volume={30},
	year={2017}
}

@inproceedings{sfid,
	title={Generating images with sparse representations},
	author={Nash, Charlie and Menick, Jacob and Dieleman, Sander and Battaglia, Peter},
	booktitle={International Conference on Machine Learning},
	pages={7958--7968},
	year={2021},
	organization={PMLR}
}

@article{is,
	title={Improved techniques for training gans},
	author={Salimans, Tim and Goodfellow, Ian and Zaremba, Wojciech and Cheung, Vicki and Radford, Alec and Chen, Xi},
	journal={Advances in neural information processing systems},
	volume={29},
	year={2016}
}

@article{precrecall,
	title={Improved precision and recall metric for assessing generative models},
	author={Kynk{\"a}{\"a}nniemi, Tuomas and Karras, Tero and Laine, Samuli and Lehtinen, Jaakko and Aila, Timo},
	journal={Advances in neural information processing systems},
	volume={32},
	year={2019}
}

@inproceedings{xu2018attngan,
	title={Attngan: Fine-grained text to image generation with attentional generative adversarial networks},
	author={Xu, Tao and Zhang, Pengchuan and Huang, Qiuyuan and Zhang, Han and Gan, Zhe and Huang, Xiaolei and He, Xiaodong},
	booktitle={IEEE/CVF Conference on Computer Vision and Pattern Recognition (CVPR)},
	pages={1316--1324},
	year={2018},
}

@inproceedings{zhu2019dm,
	title={Dm-gan: Dynamic memory generative adversarial networks for text-to-image synthesis},
	author={Zhu, Minfeng and Pan, Pingbo and Chen, Wei and Yang, Yi},
	booktitle={IEEE/CVF Conference on Computer Vision and Pattern Recognition (CVPR)},
	pages={5795--5803},
	year={2019},
}

@inproceedings{gu2022vector,
	title={Vector quantized diffusion model for text-to-image synthesis},
	author={Gu, Shuyang and Chen, Dong and Bao, Jianmin and Wen, Fang and Zhang, Bo and Chen, Dongdong and Yuan, Lu and Guo, Baining},
	booktitle={IEEE/CVF conference on computer vision and pattern recognition (CVPR)},
	pages={10686--10696},
	year={2022},
}

@inproceedings{tao2022df,
	title={Df-gan: A simple and effective baseline for text-to-image synthesis},
	author={Tao, Ming and Tang, Hao and Wu, Fei and Jing, Xiao-Yuan and Bao, Bing-Kun and Xu, Changsheng},
	booktitle={IEEE/CVF conference on computer vision and pattern recognition (CVPR)},
	pages={16515--16525},
	year={2022}
}

@inproceedings{zhang2021cross,
	title={Cross-modal contrastive learning for text-to-image generation},
	author={Zhang, Han and Koh, Jing Yu and Baldridge, Jason and Lee, Honglak and Yang, Yinfei},
	booktitle={IEEE/CVF conference on computer vision and pattern recognition (CVPR)},
	pages={833--842},
	year={2021},
}

@inproceedings{fan2023frido,
	title={Frido: Feature pyramid diffusion for complex scene image synthesis},
	author={Fan, Wan-Cyuan and Chen, Yen-Chun and Chen, DongDong and Cheng, Yu and Yuan, Lu and Wang, Yu-Chiang Frank},
	booktitle={AAAI Conference on Artificial Intelligence (AAAI)},
	pages={579--587},
	year={2023}
}

@inproceedings{zhou2022towards,
	title={Towards language-free training for text-to-image generation},
	author={Zhou, Yufan and Zhang, Ruiyi and Chen, Changyou and Li, Chunyuan and Tensmeyer, Chris and Yu, Tong and Gu, Jiuxiang and Xu, Jinhui and Sun, Tong},
	booktitle={IEEE/CVF Conference on Computer Vision and Pattern Recognition (CVPR)},
	pages={17886--17896},
	year={2022},
}

@inproceedings{bao2023all,
	title={All are worth words: A vit backbone for diffusion models},
	author={Bao, Fan and Nie, Shen and Xue, Kaiwen and Cao, Yue and Li, Chongxuan and Su, Hang and Zhu, Jun},
	booktitle={IEEE/CVF Conference on Computer Vision and Pattern Recognition (CVPR)},
	pages={22669--22679},
	year={2023},
}

@inproceedings{shin2025exploring,
	title={Exploring multimodal diffusion transformers for enhanced prompt-based image editing},
	author={Shin, Joonghyuk and Hwang, Alchan and Kim, Yujin and Kim, Daneul and Park, Jaesik},
	booktitle={IEEE/CVF International Conference on Computer Vision (ICCV)},
	pages={19492--19502},
	year={2025},
}

@article{
	zheng2024fast,
	title={Fast Training of Diffusion Models with Masked Transformers},
	author={Hongkai Zheng and Weili Nie and Arash Vahdat and Anima Anandkumar},
	journal={Transactions on Machine Learning Research},
	issn={2835-8856},
	year={2024},
}

@article{yao2024fasterdit,
	title={Fasterdit: Towards faster diffusion transformers training without architecture modification},
	author={Yao, Jingfeng and Wang, Cheng and Liu, Wenyu and Wang, Xinggang},
	journal={Advances in Neural Information Processing Systems (NeurIPS)},
	pages={56166--56189},
	year={2024}
}

@inproceedings{assran2023self,
	title={Self-supervised learning from images with a joint-embedding predictive architecture},
	author={Assran, Mahmoud and Duval, Quentin and Misra, Ishan and Bojanowski, Piotr and Vincent, Pascal and Rabbat, Michael and LeCun, Yann and Ballas, Nicolas},
	booktitle={IEEE/CVF Conference on Computer Vision and Pattern Recognition (CVPR)},
	pages={15619--15629},
	year={2023},
}

@inproceedings{radford2021learning,
	title={Learning transferable visual models from natural language supervision},
	author={Radford, Alec and Kim, Jong Wook and Hallacy, Chris and Ramesh, Aditya and Goh, Gabriel and Agarwal, Sandhini and Sastry, Girish and Askell, Amanda and Mishkin, Pamela and Clark, Jack and others},
	booktitle={International Conference on Machine Learning (ICML)},
	pages={8748--8763},
	year={2021},
}

@inproceedings{wang2026ddt,
	title={Ddt: Decoupled diffusion transformer},
	author={Wang, Shuai and Tian, Zhi and Huang, Weilin and Wang, Limin},
	booktitle={IEEE/CVF Conference on Computer Vision and Pattern Recognition (CVPR)},
	pages={40633--40642},
	year={2026}
}

@article{gao2023mdtv2,
	title={Mdtv2: Masked diffusion transformer is a strong image synthesizer},
	author={Gao, Shanghua and Zhou, Pan and Cheng, Ming-Ming and Yan, Shuicheng},
	journal={arXiv preprint arXiv:2303.14389},
	year={2023}
}

@article{jabri2022scalable,
	title={Scalable adaptive computation for iterative generation},
	author={Jabri, Allan and Fleet, David and Chen, Ting},
	journal={arXiv preprint arXiv:2212.11972},
	year={2022}
}

@article{chen2025pixelflow,
	title={Pixelflow: Pixel-space generative models with flow},
	author={Chen, Shoufa and Ge, Chongjian and Zhang, Shilong and Sun, Peize and Luo, Ping},
	journal={arXiv preprint arXiv:2504.07963},
	year={2025}
}

@inproceedings{wang2026pixnerd,
	title={Pixnerd: Pixel neural field diffusion},
	author={Wang, Shuai and Gao, Ziteng and Zhu, Chenhui and Huang, Weilin and Wang, Limin},
	booktitle={International Conference on Learning Representations (ICLR)},
	pages={43559--43580},
	year={2026}
}

@inproceedings{hoogeboom2025simpler,
	title={Simpler diffusion: 1.5 fid on imagenet512 with pixel-space diffusion},
	author={Hoogeboom, Emiel and Mensink, Thomas and Heek, Jonathan and Lamerigts, Kay and Gao, Ruiqi and Salimans, Tim},
	booktitle={IEEE/CVF Conference on Computer Vision and Pattern Recognition (CVPR)},
	pages={18062--18071},
	year={2025},
}

@article{zhai2024normalizing,
	title={Normalizing flows are capable generative models},
	author={Zhai, Shuangfei and Zhang, Ruixiang and Nakkiran, Preetum and Berthelot, David and Gu, Jiatao and Zheng, Huangjie and Chen, Tianrong and Bautista, Miguel Angel and Jaitly, Navdeep and Susskind, Josh},
	journal={arXiv preprint arXiv:2412.06329},
	year={2024}
}

@inproceedings{li2026back,
	title={Back to basics: Let denoising generative models denoise},
	author={Li, Tianhong and He, Kaiming},
	booktitle={IEEE/CVF Conference on Computer Vision and Pattern Recognition (CVPR)},
	pages={36115--36125},
	year={2026}
}

@inproceedings{yu2026pixeldit,
	title={Pixeldit: Pixel diffusion transformers for image generation},
	author={Yu, Yongsheng and Xiong, Wei and Nie, Weili and Sheng, Yichen and Liu, Shiqiu and Luo, Jiebo},
	booktitle={IEEE/CVF Conference on Computer Vision and Pattern Recognition (CVPR)},
	pages={14273--14282},
	year={2026}
}

@inproceedings{ma2026deco,
	title={Deco: Frequency-decoupled pixel diffusion for end-to-end image generation},
	author={Ma, Zehong and Wei, Longhui and Wang, Shuai and Zhang, Shiliang and Tian, Qi},
	booktitle={IEEE/CVF Conference on Computer Vision and Pattern Recognition (CVPR)},
	pages={43600--43610},
	year={2026}
}

@article{kingma2014adam,
	title={Adam: A method for stochastic optimization},
	author={Kingma, Diederik P and Ba, Jimmy},
	journal={arXiv preprint arXiv:1412.6980},
	year={2014}
}

@article{loshchilov2017decoupled,
	title={Decoupled weight decay regularization},
	author={Loshchilov, Ilya and Hutter, Frank},
	journal={arXiv preprint arXiv:1711.05101},
	year={2017}
}

@inproceedings{kornblith2019similarity,
	title={Similarity of neural network representations revisited},
	author={Kornblith, Simon and Norouzi, Mohammad and Lee, Honglak and Hinton, Geoffrey},
	booktitle={International Conference on Machine Learning (ICML)},
	pages={3519--3529},
	year={2019},
}

@article{huh2024platonic,
	title={The platonic representation hypothesis},
	author={Huh, Minyoung and Cheung, Brian and Wang, Tongzhou and Isola, Phillip},
	journal={International Conference on Machine Learning (ICML)},
	year={2024}
}

@article{van2008visualizing,
	title={Visualizing data using t-SNE.},
	author={Van der Maaten, Laurens and Hinton, Geoffrey},
	journal={Journal of machine learning research},
	volume={9},
	number={11},
	year={2008}
}

@inproceedings{xiao2026divide,
  title={Divide and conquer: Decoupled representation alignment for multimodal world models},
  author={Xiao, Junyuan and Liang, Dingkang and Zhou, Xin and Ye, Yixuan and Su, Tongtong and Yi, Guangmo and Xia, Bin and Lyu, Qiang and Shi, Shurui and Huang, Jun and others},
  booktitle={European Conference on Computer Vision (ECCV)},
  pages={433--451},
  year={2026},
}
}

\clearpage
\setcounter{page}{1}
\maketitlesupplementary

\section{Additional Experimental Results}

\subsection{t-SNE Visualization of VAE Latents}
\begin{figure}[!h]
	\centering
	\includegraphics[width=0.5\textwidth]{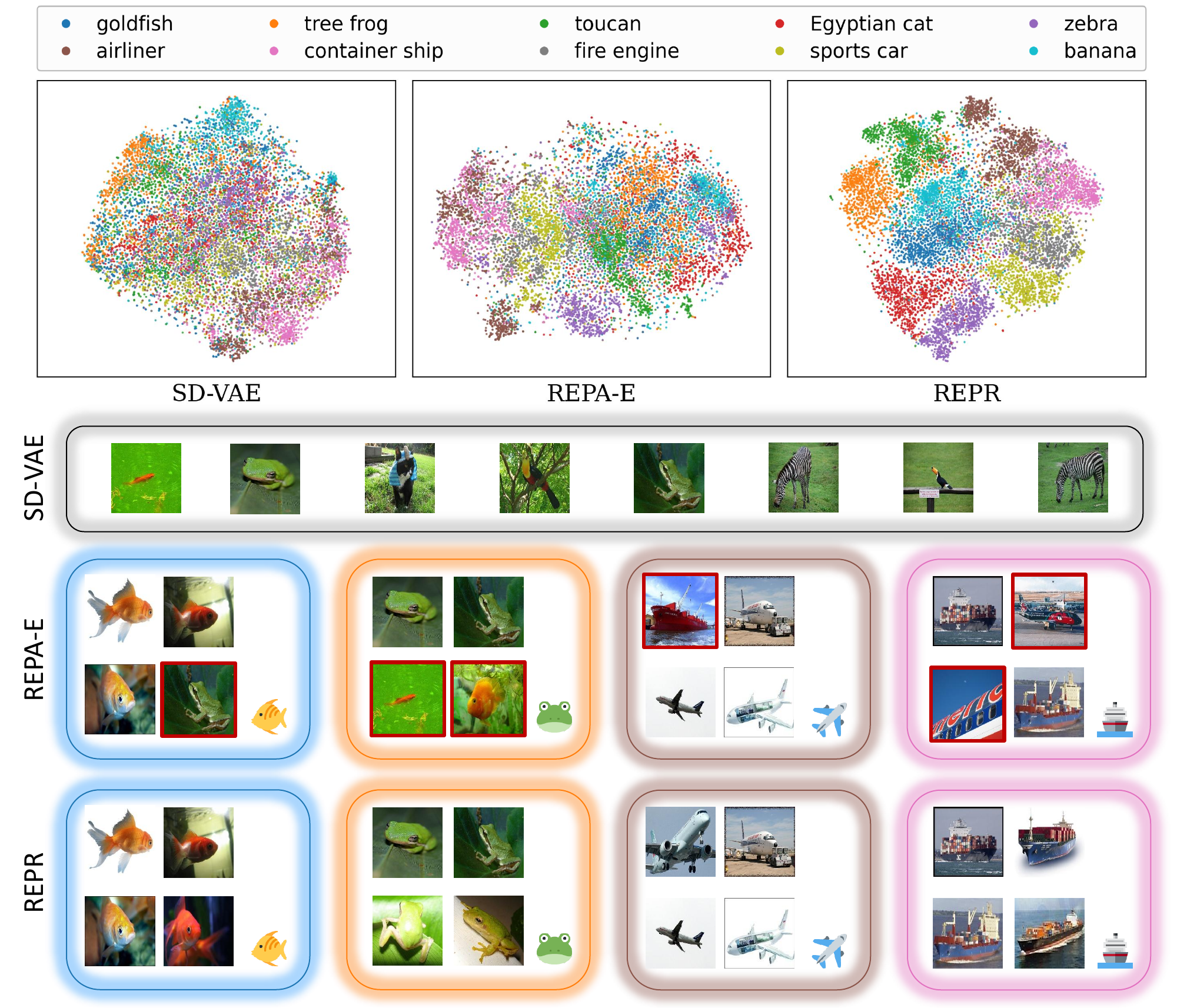}
	\caption{
		t-SNE visualization results of different methods.
	}
	\label{fig:tsne_vis}
\end{figure}

We use t-SNE \citep{van2008visualizing} to visualize the VAE latents of different methods. We sample ten classes from ImageNet, and the visualization results are shown in Fig. \ref{fig:tsne_vis}. 
Different classes overlap extensively in the SD-VAE latent, indicating weak semantic-level organization. REPA-E shows clearer class-wise cluster for several categories, but classes with similar visual cues remain difficult to separate. For instance, goldfish and tree frog images with similar green tones appear in each other's example groups. REPR yields more distinct class clusters, and its example groups depict the same object category across variations in color, viewpoint, and background. These qualitative results suggest that reconstructing pretrained visual representations helps the VAE latents preserve semantic information.

\subsection{Analysis on Reconstructed Tokens}
\begin{figure*}[t]
	\centering
	\includegraphics[width=1\textwidth]{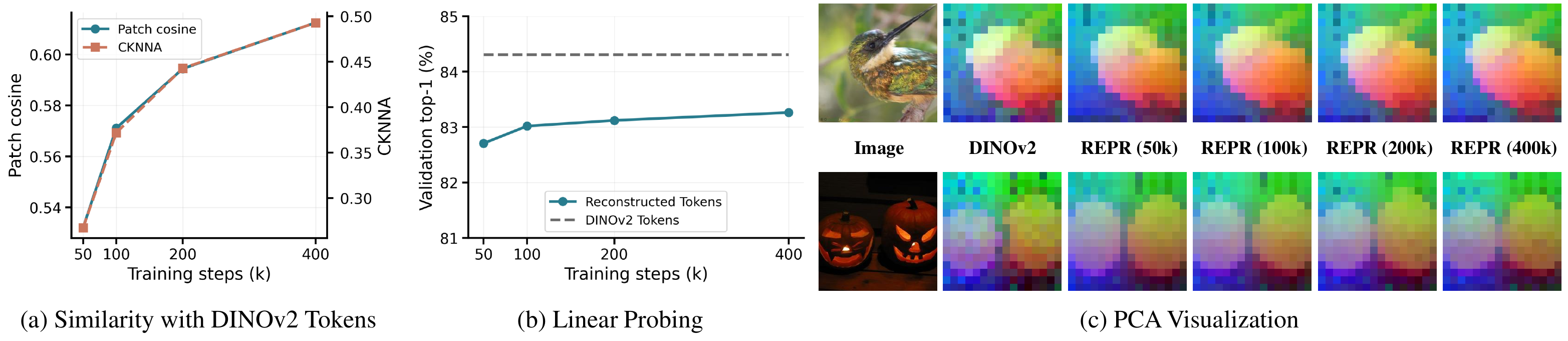}
	\caption{
		Analysis on reconstructed tokens. (a) Mean cosine similarity and CKNNA between reconstructed tokens and DINOv2 tokens. (b) Validation top-1 accuracy of reconstructed tokens and DINOv2 tokens. (c) PCA visualizations of reconstructed tokens and DINOv2 tokens.
	}
	\label{fig:token_vis}
\end{figure*}

We investigate the semantic properties of tokens reconstructed by the VAE decoder. As shown in Fig.~\ref{fig:token_vis}(a), we first measure the cosine similarity and CKNNA score between generated tokens and patch tokens of DINOv2. From $50$K to $400$K steps, the cosine similarity increases from approximately $0.53$ to $0.61$, while CKNNA rises from approximately $0.27$ to $0.49$. These improvements indicate stronger correspondence at individual patch locations and greater consistency in the neighborhood structure of image representations. We then evaluate the performance of linear probing as shown in Fig.~\ref{fig:token_vis}(b). We retain the original DINOv2 class token and replace the spatially averaged DINOv2 patch features with those of the reconstructed tokens. Validation top-1 accuracy increases from approximately $82.7\%$ to $83.3\%$ across the training steps, approaching the performance obtained with the original DINOv2 features. This small accuracy gap supports the compatibility of reconstructed patch tokens with the pretrained classifier's feature space. Finally, we present the PCA visualizations of the reconstructed tokens in Fig.~\ref{fig:token_vis}(c).
The reconstructed tokens reproduce prominent regional patterns in the reference maps, including the broad separation between foreground and background. These patterns are already visible at $50$K training steps and remain consistent across subsequent training steps, providing qualitative evidence that semantic reconstruction preserves the dominant spatial organization of the teacher representations.

\subsection{512$\times$512 ImageNet Experiment}
We conduct experiments on ImageNet at $512 \times 512$ to evaluate the performance of REPR under high resolution. We use SD-VAE as the tokenizer and SiT-L as the diffusion model, trained for 100K steps. We report the performance without classifier-free guidance. As shown in Tab. \ref{tab:imagenet-512}, REPR achieves improvements in generation quality compared with REPA-E.

\begin{table}[h]
	\centering
	\small
	\caption{{Scaling REPR to Higher Resolution}. System-level results on ImageNet-512 with $64 \times 64$ latents using SiT-L at 100K steps without classifier-free guidance.}
	\begin{tabular}{lccccc}
		\toprule
		\textbf{Method} & \textbf{gFID}$\downarrow$ & \textbf{sFID}$\downarrow$ & \textbf{IS}$\uparrow$ & \textbf{Prec.}$\uparrow$ & \textbf{Rec.}$\uparrow$ \\
		\midrule
		REPA           & 22.2 & 5.68 & 58.3  & 0.74 & 0.60 \\
		REPA-E & {12.8} & {4.60} & {90.6} & {0.79} & \textbf{0.61} \\
		\rowcolor{blue!10}
		REPR & \textbf{10.5} & \textbf{4.28} & \textbf{106.9} & \textbf{0.84} & 0.59 \\
		\bottomrule
	\end{tabular}
	\label{tab:imagenet-512}
	\vskip -0.1in
\end{table}

\subsection{Text-to-Image Generation Experiment}
\begin{table}[t]
	\centering
	\caption{{Quantitative comparison on text-to-image generation}.}
	\resizebox{.48\textwidth}{!}{
		\begin{tabular}{lcc}
			\toprule
			Method & Type & FID$\downarrow$ \\
			\midrule
			AttnGAN \citep{xu2018attngan}     & GAN                & 35.49 \\
			DM-GAN \citep{zhu2019dm}          & GAN                & 32.64 \\
			VQ-Diffusion \citep{gu2022vector} & Discrete Diffusion & 19.75 \\
			DF-GAN \citep{tao2022df}          & GAN                & 19.32 \\
			XMC-GAN \citep{zhang2021cross}    & GAN                & \pz9.33 \\
			Frido  \citep{fan2023frido}       & Diffusion          & \pz8.97 \\
			LAFITE \citep{zhou2022towards}     & GAN                & \pz8.12 \\
			\arrayrulecolor{black!30}\midrule
			U-Net \citep{bao2023all}           & Diffusion          & \pz7.32 \\
			U-ViT-S/2 \citep{bao2023all}       & Diffusion          & \pz5.95 \\
			U-ViT-S/2 (Deep) \citep{bao2023all}& Diffusion          & \pz5.48 \\
			\arrayrulecolor{black!30}\midrule
			MMDiT (SDE; NFE=250) \citep{shin2025exploring}               & Diffusion          & \pz5.30 \\
			MMDiT+REPA (SDE; NFE=250) \citep{yu2025repa} & Diffusion          & {\pz4.14} \\
			\arrayrulecolor{black!30}\midrule
			\rowcolor{blue!8}\textbf{MMDiT+REPR (SDE; NFE=250) }& Diffusion          & \textbf{\pz3.00} \\
			\arrayrulecolor{black}\bottomrule
		\end{tabular}
	}
	\label{tab:t2i}
\end{table}

We further evaluate REPR on text-to-image generation to examine its applicability beyond class-conditional synthesis. Following the protocol of REPA~\citep{yu2025repa}, we train on the MS-COCO training split and evaluate on the validation split at $256\times256$ resolution. We adopt MMDiT~\citep{shin2025exploring} as the generative backbone, which jointly processes image patches and text embeddings through multimodal attention. The model consists of 24 transformer blocks with a hidden dimension of 768, and caption embeddings are extracted using a pretrained CLIP text encoder. The diffusion backbone is trained from scratch for 150K iterations with a batch size of 256. For quantitative evaluation, we use SDE sampling with 250 function evaluations.

\begin{figure*}[!t]
	\centering
	\includegraphics[width=1\textwidth]{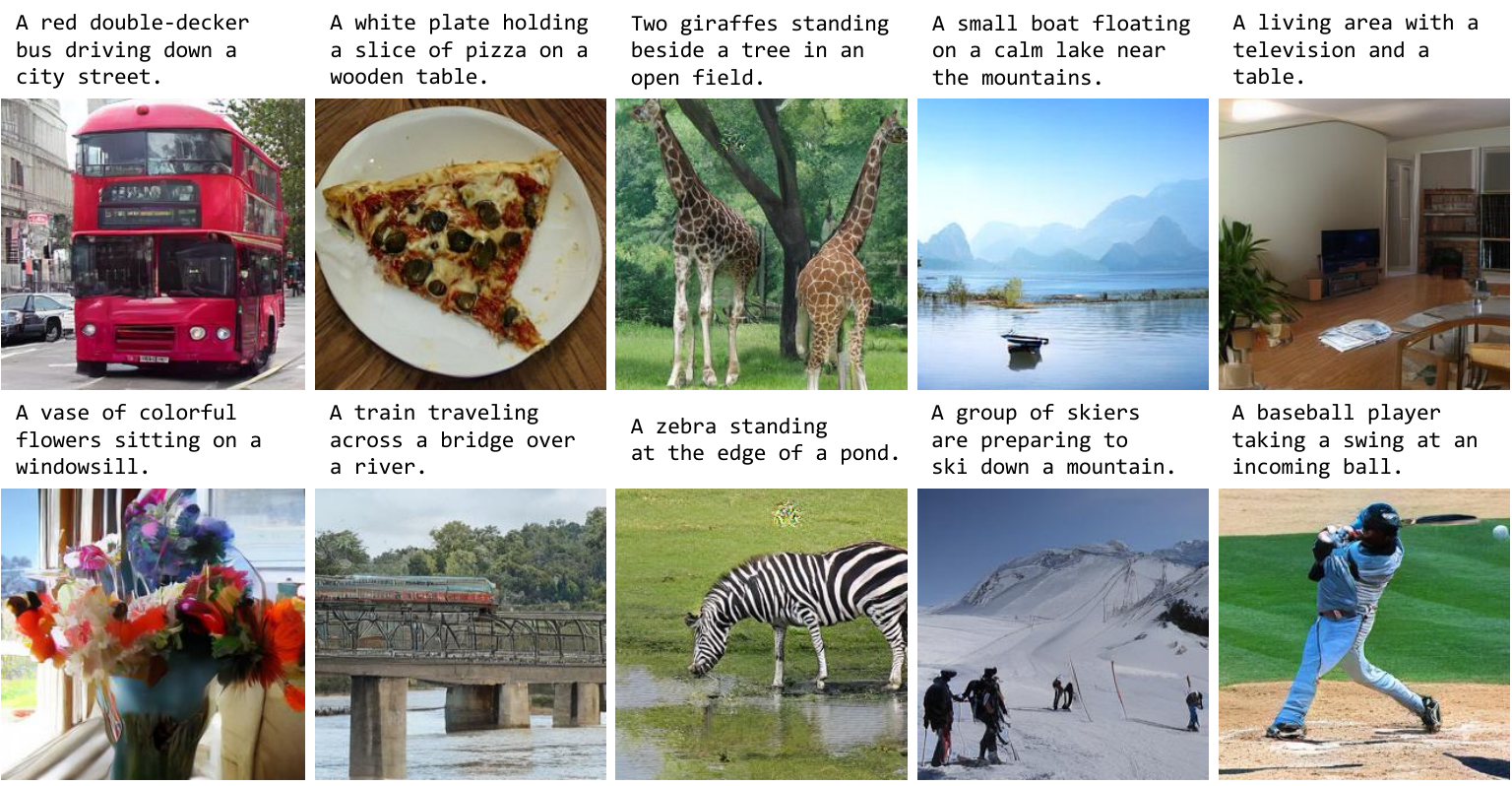}
	\caption{
		Qualitative results on text-to-image generation (MS-COCO).
	}
	\label{fig:t2i_vis}
\end{figure*}

As shown in Tab.~\ref{tab:t2i}, MMDiT+REPR achieves an FID of $3.00$, improving over the original MMDiT baseline and MMDiT+REPA. These correspond to relative FID reductions of approximately $43.4\%$ and $27.5\%$, respectively. REPR also obtains the lowest FID among the methods. The improvement over REPA suggests that visual representation supervision remains beneficial, even when textual conditioning is already available. By supervising representation reconstruction through the VAE and semantic prediction through the estimated clean latent, REPR extends this supervision across both the autoencoding and denoising pathways. These results demonstrate that the benefits of REPR extend to text-conditioned generation, supporting its applicability across different conditioning settings. We also report visualization results in Fig. ~\ref{fig:t2i_vis}.

\subsection{Computational Cost}
We summarize the training overhead in Tab.~\ref{tab:training_gpus}, reporting the  computational costs required to achieve the same performance. All experiments are conducted on NVIDIA A100 GPUs. Our results show that REPR requires only 170K training steps to reach the performance level of REPA-E trained for 400K steps, reducing GPU hours by 38.89\%. The result highlights the training efficiency of REPR, demonstrating faster convergence and significantly lower training overhead compared to prior methods.

\begin{table}[h]
	\centering
	\footnotesize
	\caption{Training overhead comparison.}
	\setlength{\tabcolsep}{3mm}{
		\begin{tabular}{lccc}
			\toprule
			Model   & Training steps $\downarrow$ & FID$\downarrow$ & All GPU hours$\downarrow$   \\
			\midrule
			REPA-E & 400K  & 4.07  & 54 \\
			\rowcolor{blue!8}\textbf{{REPR}} & \textbf{170K} & \textbf{4.04} & \textbf{33} (-38.89$\%$)  \\
			\arrayrulecolor{black!40}\midrule
		\end{tabular}
	}
	\label{tab:training_gpus}
	\vspace{-0.5cm}
\end{table}

\begin{figure*}[t]
	\centering
	\includegraphics[width=1\textwidth]{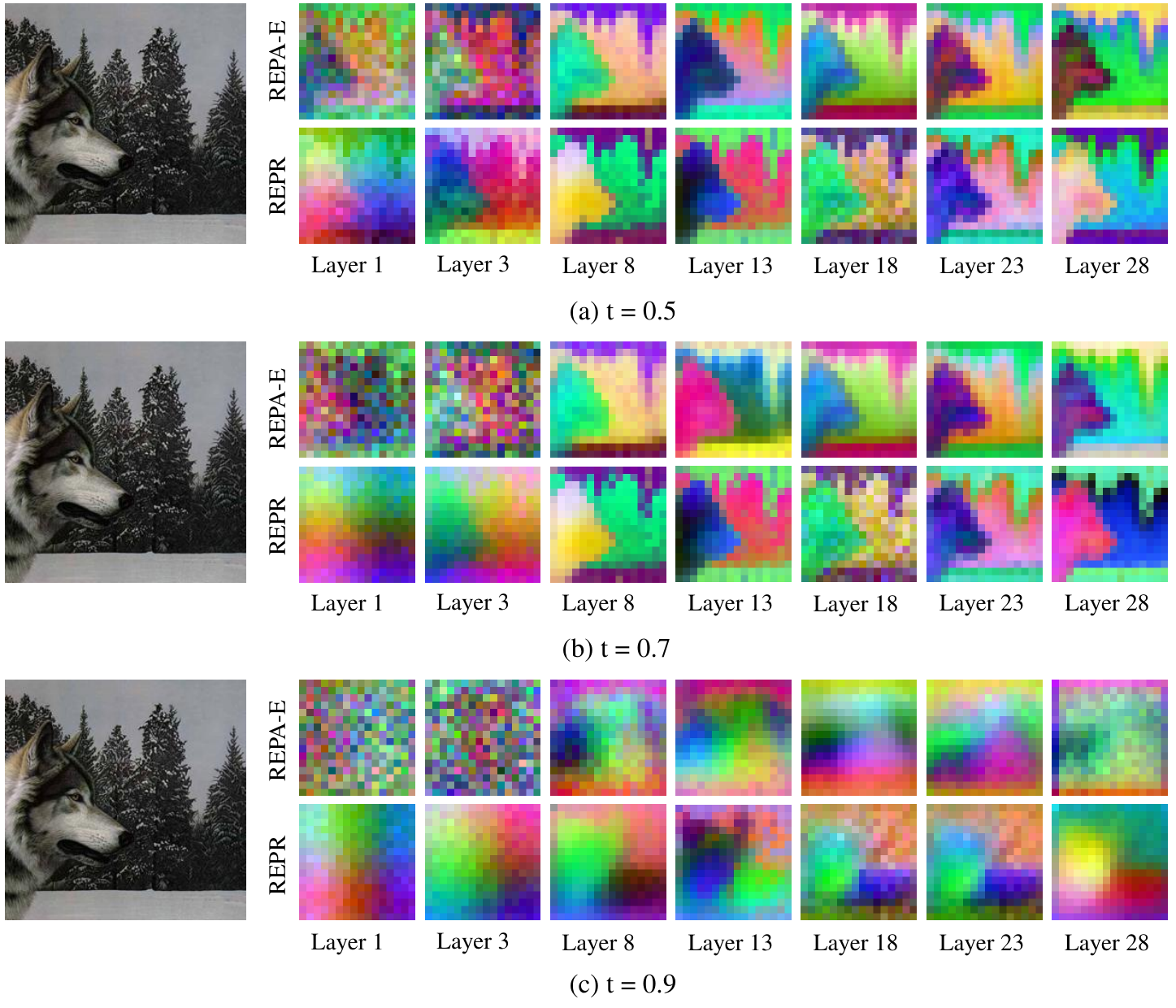}
	\caption{
		Layer-wise PCA visualizations of REPA-E and REPR.
	}
	\label{fig:pca_vis}
\end{figure*}



\subsection{Feature Visualization Results}
Fig.~\ref{fig:pca_vis} presents PCA visualizations of hidden features across transformer layers at different noise levels. REPR exhibits more coherent spatial organization in the early layers, whereas REPA-E shows stronger fluctuations between neighboring patches. This difference becomes particularly pronounced at $t=0.9$, where the initial feature maps of REPA-E appear heavily fragmented, while REPR retains broader contiguous regions. These qualitative results suggest that REPR supports more stable spatial feature extraction under noise corruption.

\subsection{More Visualization Results}
\begin{figure*}[!t]
	\centering
	\includegraphics[width=1\textwidth]{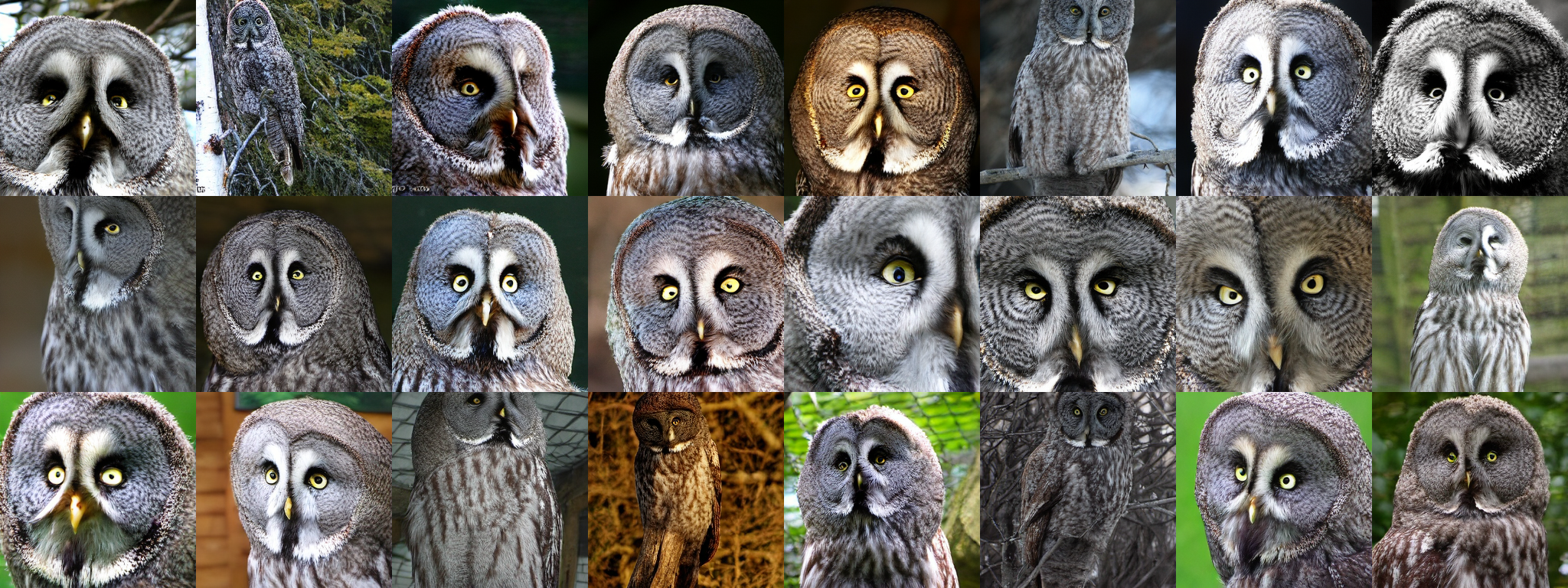}
	\caption{
		The visualization results of REPR use CFG with $w=4.0$, and the class label is "great grey owl" (24).
	}
	\label{fig:image_vis_24}
\end{figure*}

\begin{figure*}[!t]
	\centering
	\includegraphics[width=1\textwidth]{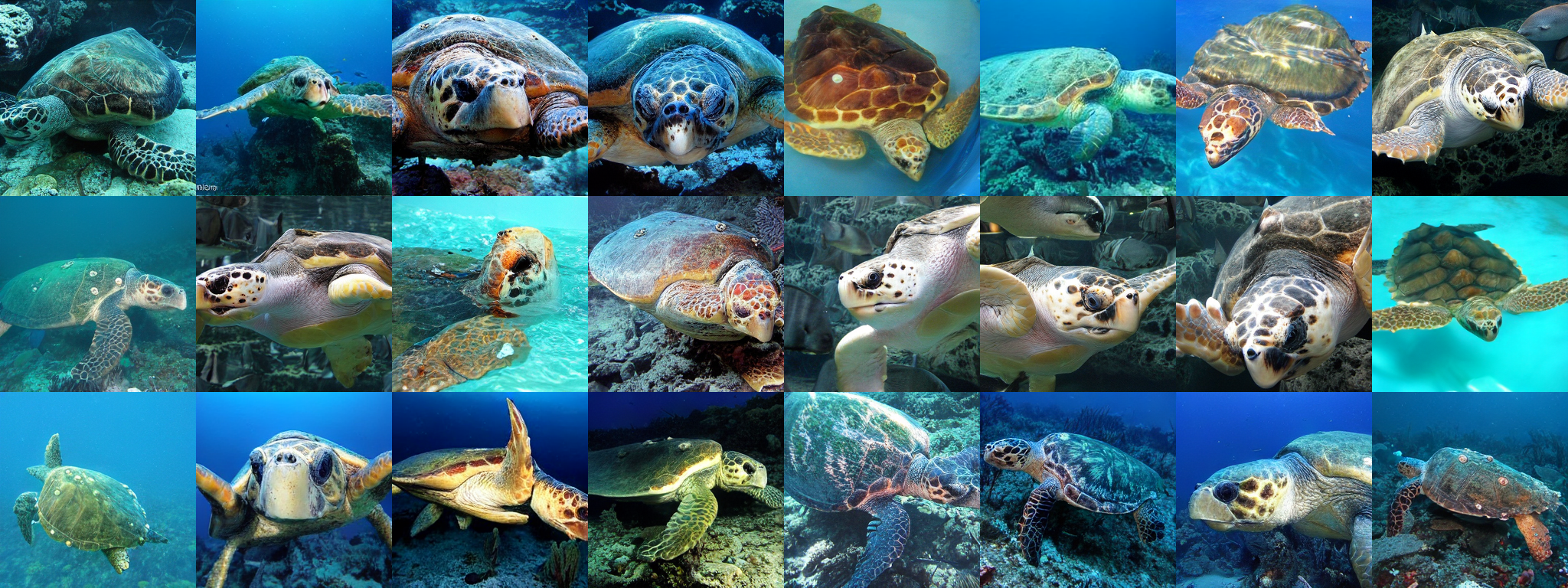}
	\caption{
		The visualization results of REPR use CFG with $w=4.0$, and the class label is "loggerhead turtle" (33).
	}
	\label{fig:image_vis_33}
\end{figure*}

\begin{figure*}[!t]
	\centering
	\includegraphics[width=1\textwidth]{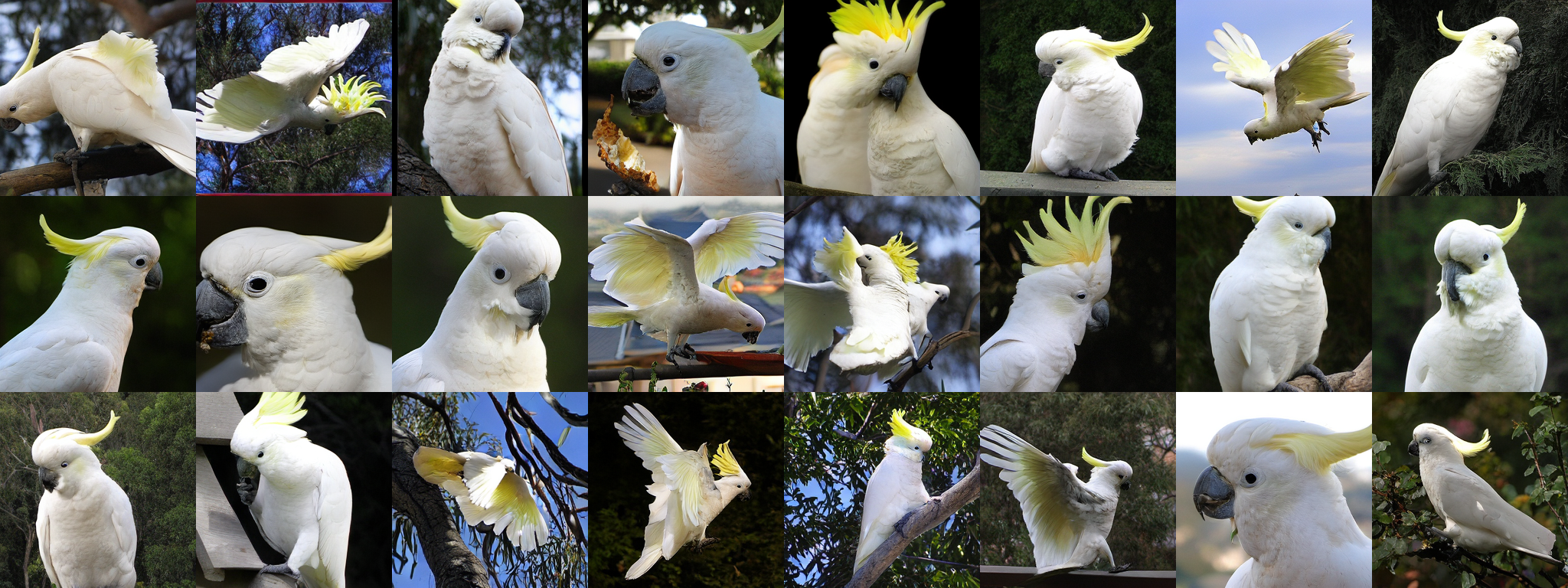}
	\caption{
		The visualization results of REPR use CFG with $w=4.0$, and the class label is "sulphur-crested cockatoo" (89).
	}
	\label{fig:image_vis_89}
\end{figure*}

\begin{figure*}[!t]
	\centering
	\includegraphics[width=1\textwidth]{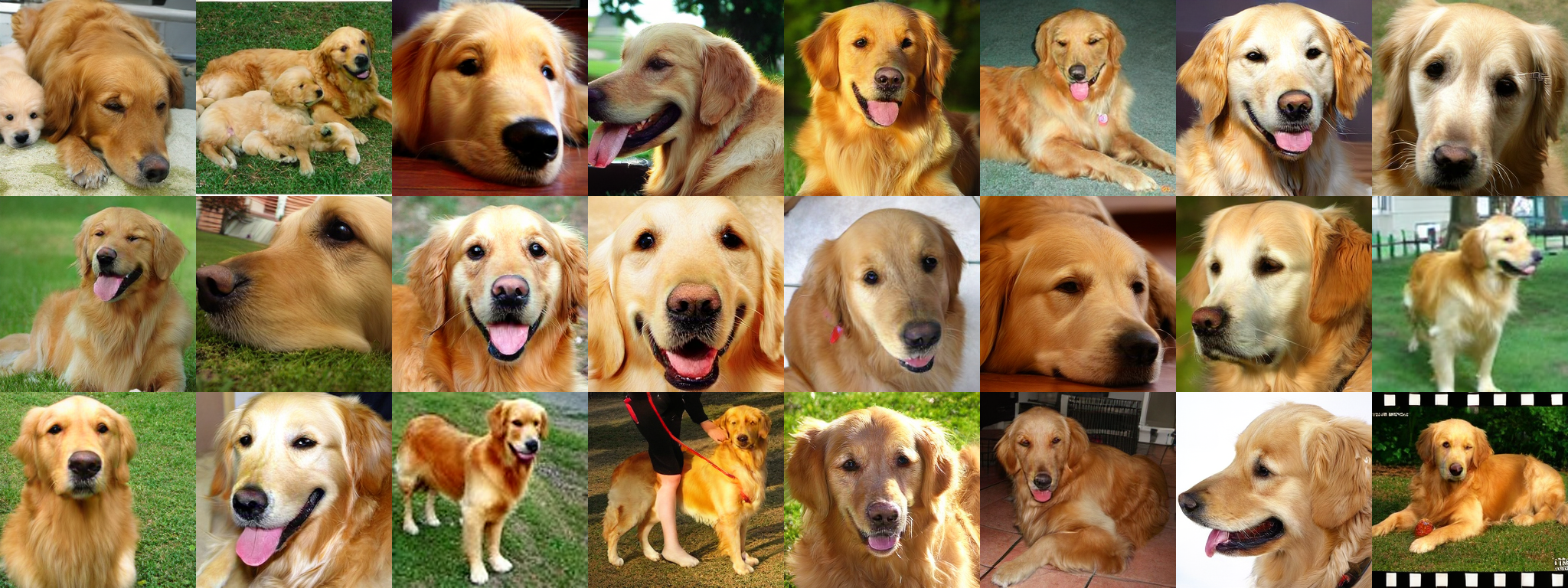}
	\caption{
		The visualization results of REPR use CFG with $w=4.0$, and the class label is "golden retriever" (207).
	}
	\label{fig:image_vis_207}
\end{figure*}

\begin{figure*}[!t]
	\centering
	\includegraphics[width=1\textwidth]{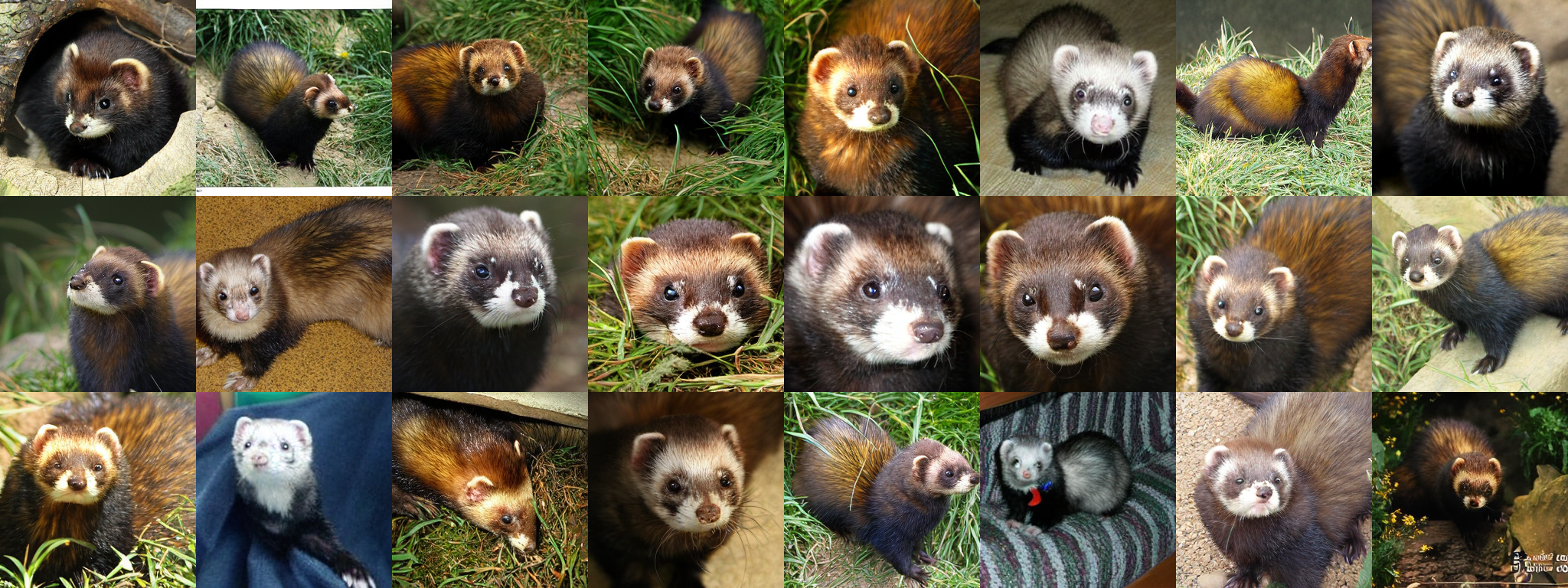}
	\caption{
		The visualization results of REPR use CFG with $w=4.0$, and the class label is "polecat" (358).
	}
	\label{fig:image_vis_358}
\end{figure*}

\begin{figure*}[!t]
	\centering
	\includegraphics[width=1\textwidth]{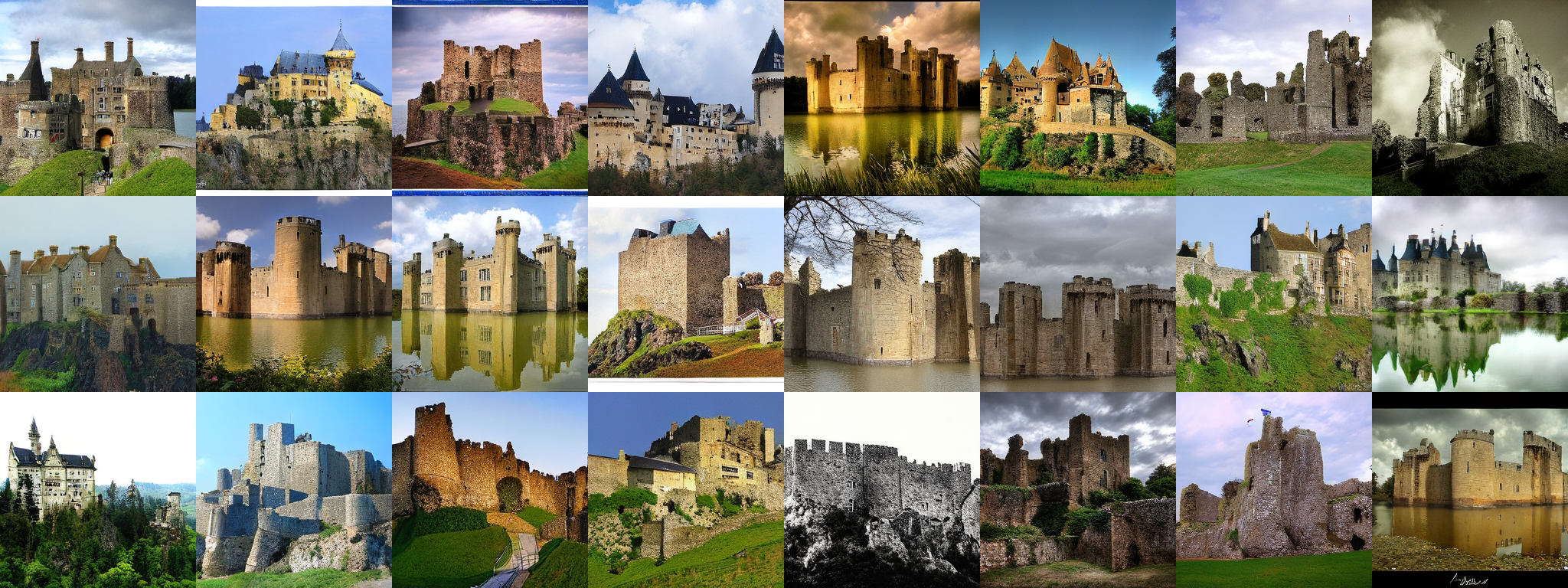}
	\caption{
		The visualization results of REPR use CFG with $w=4.0$, and the class label is "castle" (483).
	}
	\label{fig:image_vis_483}
\end{figure*}

\begin{figure*}[!t]
	\centering
	\includegraphics[width=1\textwidth]{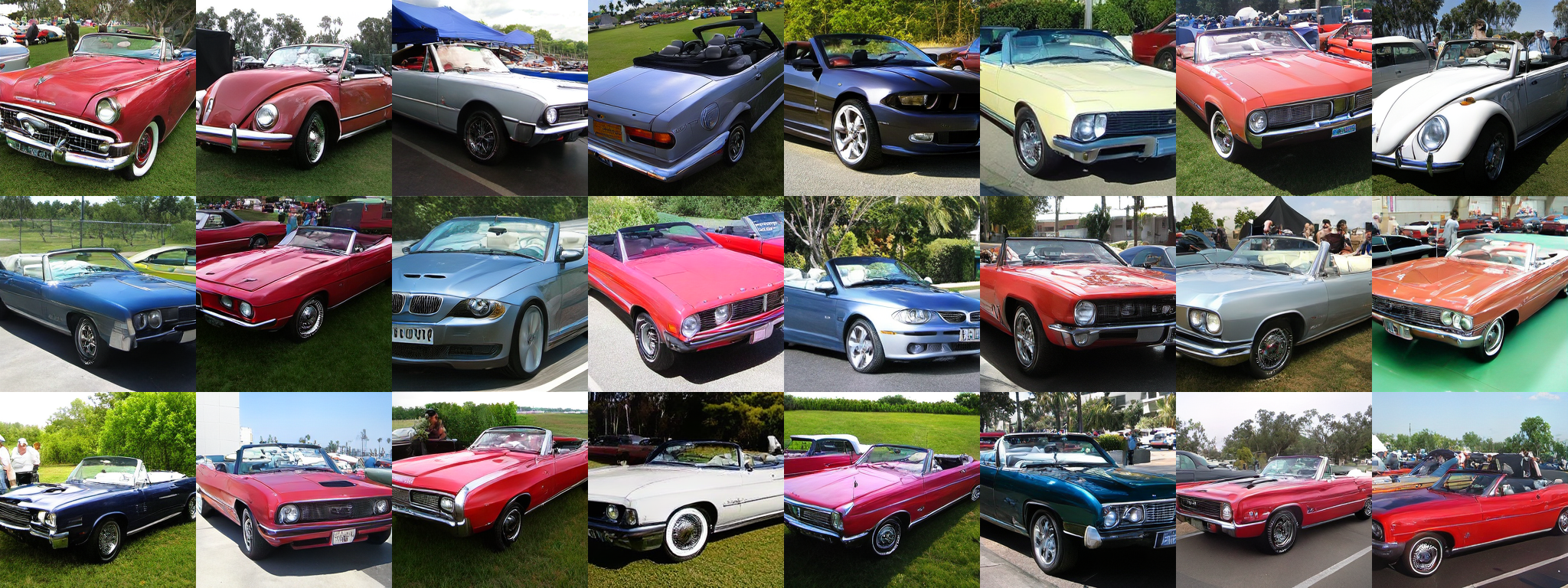}
	\caption{
		The visualization results of REPR use CFG with $w=4.0$, and the class label is "convertible" (511).
	}
	\label{fig:image_vis_511}
\end{figure*}

\begin{figure*}[!t]
	\centering
	\includegraphics[width=1\textwidth]{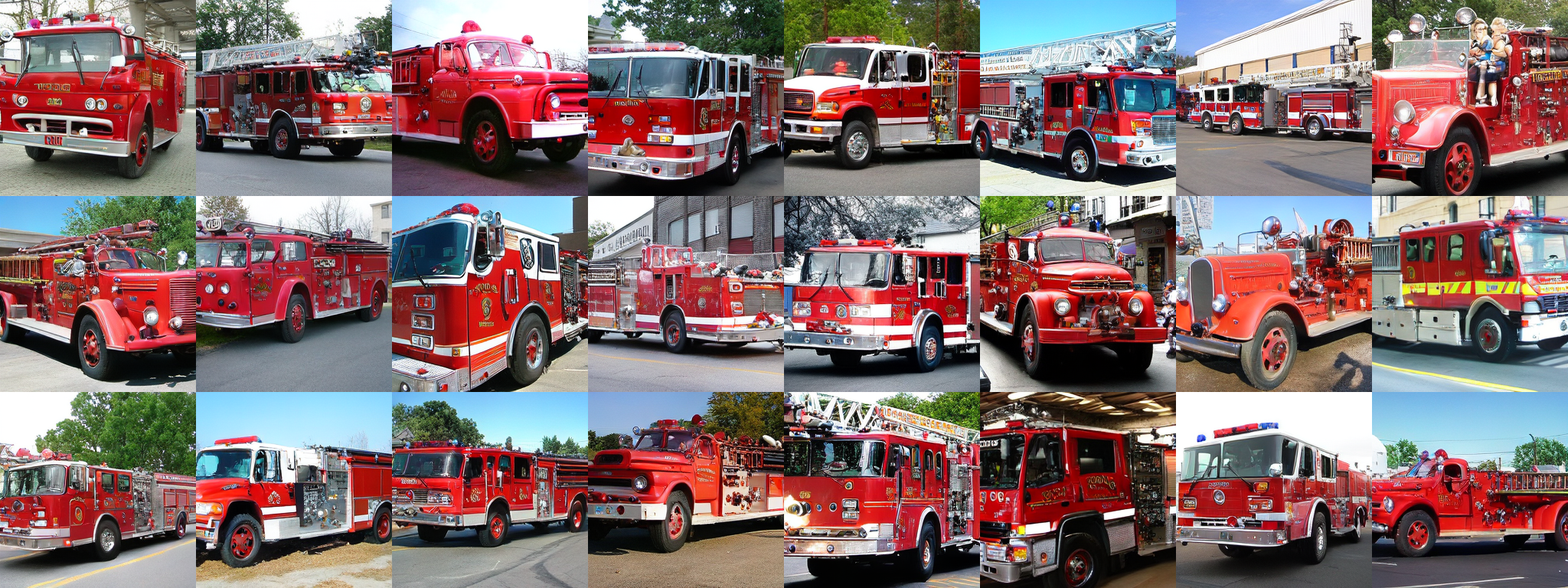}
	\caption{
		The visualization results of REPR use CFG with $w=4.0$, and the class label is "fire engine" (555).
	}
	\label{fig:image_vis_555}
\end{figure*}

\begin{figure*}[!t]
	\centering
	\includegraphics[width=1\textwidth]{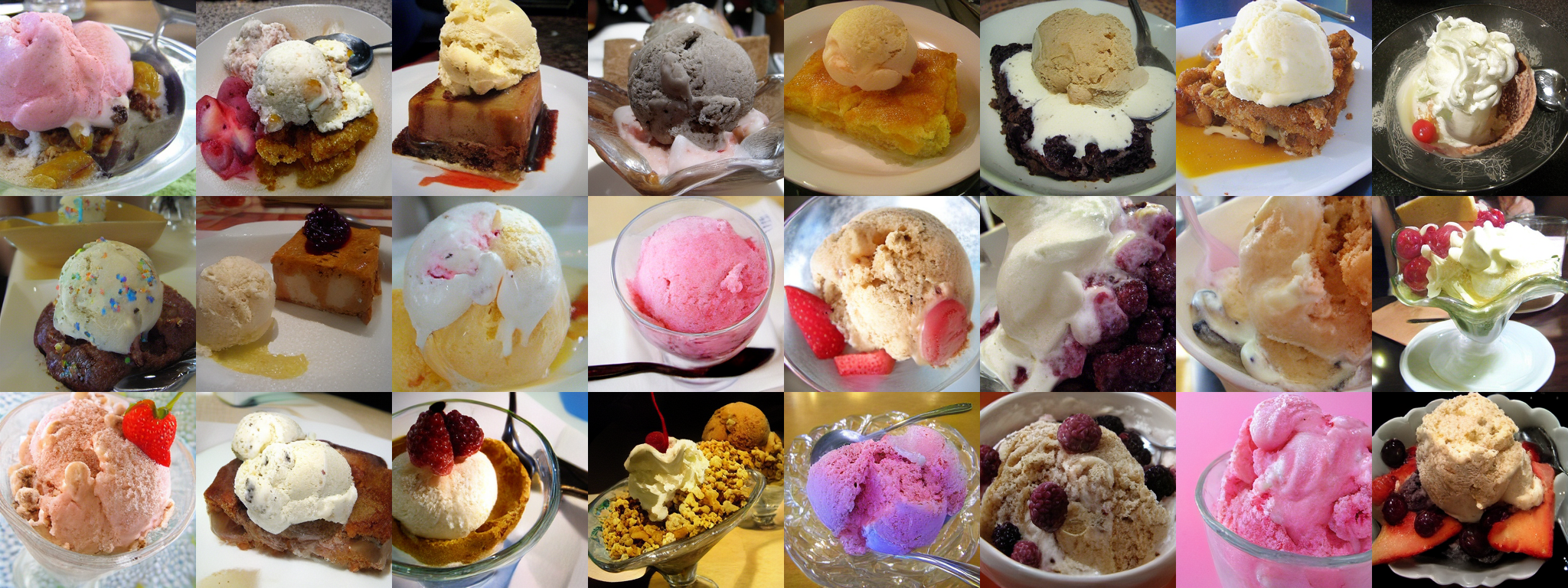}
	\caption{
		The visualization results of REPR use CFG with $w=4.0$, and the class label is "ice cream" (928).
	}
	\label{fig:image_vis_928}
\end{figure*}

\begin{figure*}[!t]
	\centering
	\includegraphics[width=1\textwidth]{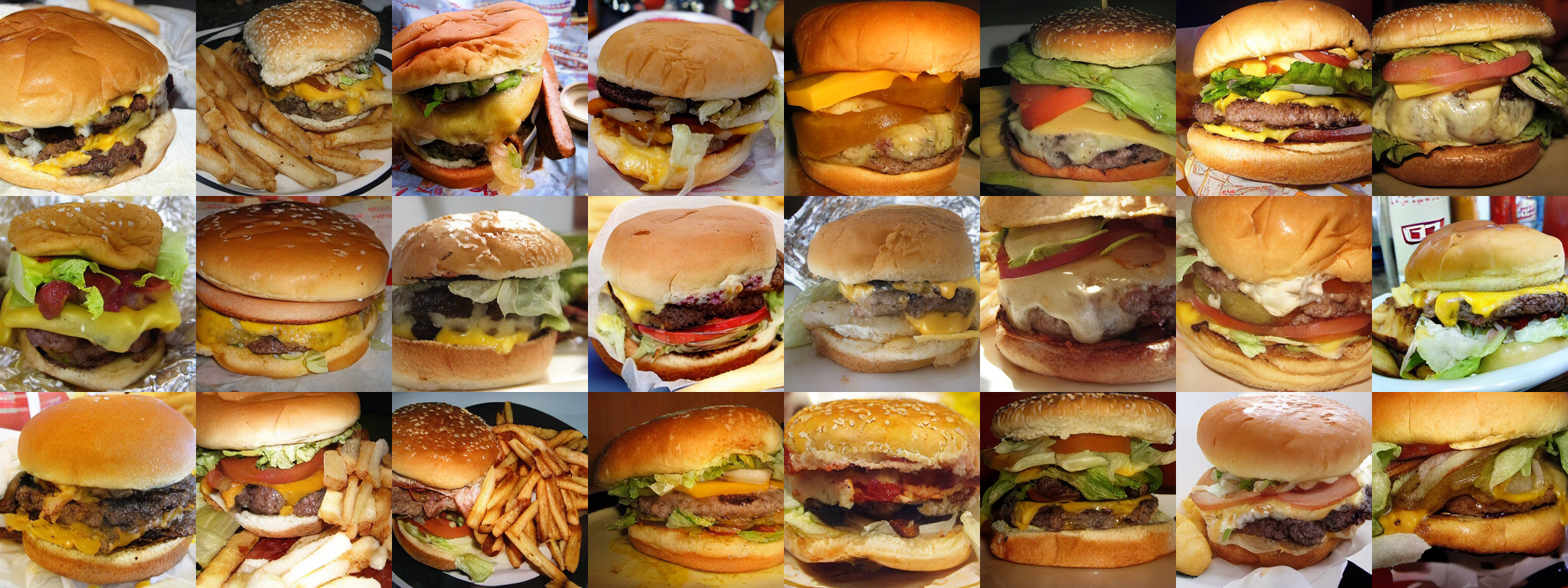}
	\caption{
		The visualization results of REPR use CFG with $w=4.0$, and the class label is "cheeseburger" (933).
	}
	\label{fig:image_vis_933}
\end{figure*}

\begin{figure*}[!t]
	\centering
	\includegraphics[width=1\textwidth]{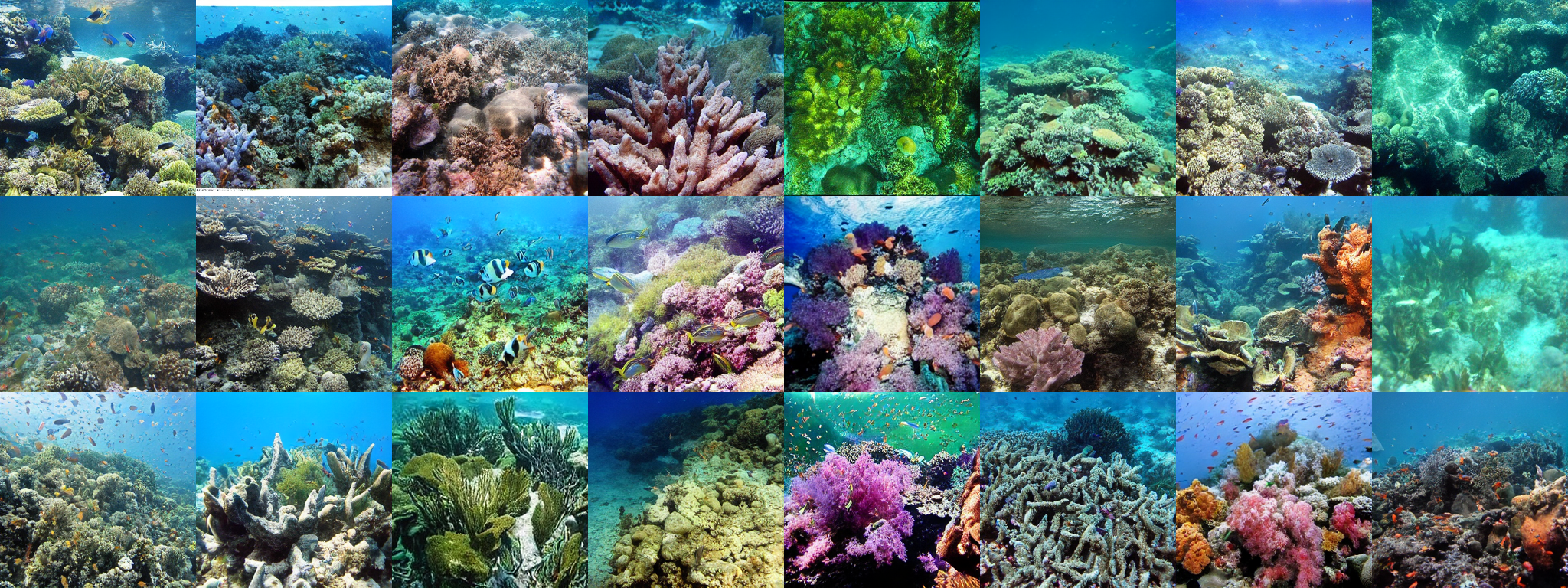}
	\caption{
		The visualization results of REPR use CFG with $w=4.0$, and the class label is "coral reef" (973).
	}
	\label{fig:image_vis_973}
\end{figure*}

\begin{figure*}[!t]
	\centering
	\includegraphics[width=1\textwidth]{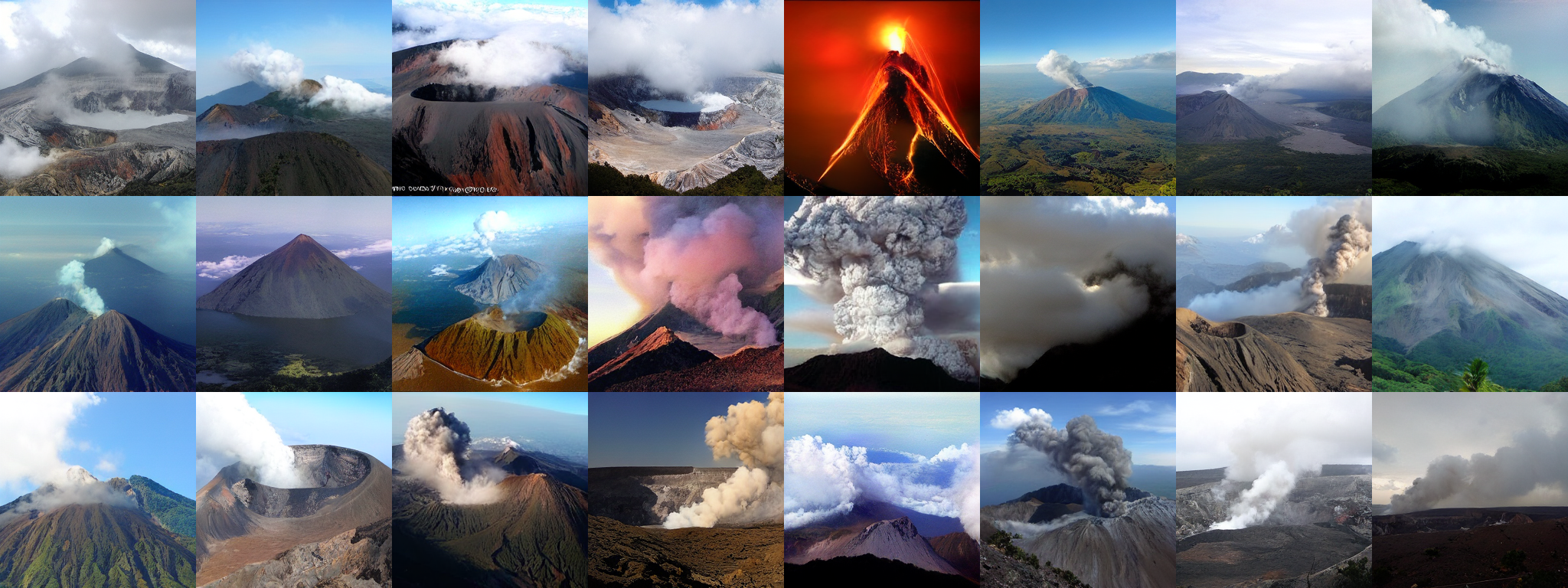}
	\caption{
		The visualization results of REPR use CFG with $w=4.0$, and the class label is "volcano" (980).
	}
	\label{fig:image_vis_980}
\end{figure*}

We present more visualizaton results of REPR in Fig. \ref{fig:image_vis_24}-\ref{fig:image_vis_980} with Classifier-Free Guidance (CFG).

\section{Experimental Setup}
\textbf{Hyperparameter Setup.} Tab.~\ref{tab:hyperpara} presents the hyperparameter configurations of REPR across different model scales. Following REPA’s experimental protocol~\citep{yu2025repa}, we employ AdamW~\citep{kingma2014adam, loshchilov2017decoupled} optimization with a batch size of 256 and adopt DINOv2-B~\citep{oquab2024dinov} as the optimal alignment model, maintaining 250 denoising steps for all inference processes.

\begin{table}[h]
	\scriptsize 
	\centering
	\setlength{\tabcolsep}{1.5mm}{
		\begin{tabular}{lccc}
			\toprule
			\textbf{Method} & REPR-B & REPR-L & REPR-XL \\
			\midrule
			\textbf{Architecture} \\
			VAE & SD-VAE & SD-VAE & SD-VAE \\
			Generative Backbone & SiT-B & SiT-L & SiT-XL \\
			Layers  & 12 & 24 & 28  \\
			Hidden dim.  & 768 & 1024 & 1152  \\
			Num. heads  & 12 & 16 & 16  \\ 
			\midrule
			\textbf{REPR settings} \\
			$\lambda_\mathrm{rec}$  & 0.5 & 0.5 & 0.5  \\
			$\lambda_\mathrm{latent}$ for SiT  & 0.5 & 0.5 & 0.5  \\
			$\lambda_\mathrm{latent}$ for VAE  & 1.5 & 1.5 & 1.5  \\
			Alignment depth  & 4 & 8 & 8  \\
			Visual encoder  & DINOv2-B & DINOv2-B & DINOv2-B  \\
			\midrule
			\textbf{Optimization} \\
			Batch size  & 256 & 256 & 256 \\ 
			Optimizer  & AdamW & AdamW & AdamW \\
			lr  & 0.0001 &  0.0001 & 0.0001 \\
			$(\beta_1, \beta_2)$  & (0.9, 0.999) & (0.9, 0.999) & (0.9, 0.999) \\
			\midrule
			\textbf{Interpolants} \\
			$\alpha_t$  & $1-t$ & $1-t$ & $1-t$ \\
			$\sigma_t$  & $t$ & $t$ & $t$  \\
			Training objective  & v-prediction & v-prediction & v-prediction \\
			Sampler  & Euler-Maruyama & Euler-Maruyama & Euler-Maruyama  \\
			Sampling steps  & 250 & 250 & 250 \\
			\arrayrulecolor{black}\bottomrule
		\end{tabular}
	}
	\caption{Hyperparameter settings across different model scales.}
	\label{tab:hyperpara}
\end{table}

\textbf{CKNNA Score.}
We evaluate representation alignment using Centered Kernel Nearest-Neighbor Alignment (CKNNA)~\citep{huh2024platonic}. CKNNA adapts Centered Kernel Alignment (CKA)~\citep{kornblith2019similarity} to emphasize local relationships shared between two representation spaces. It compares the neighborhood structure of the same images without requiring equal feature dimensionality or a learned alignment projector.

Let $a_i\in\mathbb{R}^{d_a}$ and $b_i\in\mathbb{R}^{d_b}$ denote representations of image $i$ from the diffusion model and the reference encoder, respectively.
For $n$ paired images, we construct linear kernels $K_{ij}=a_i^{\top}a_j$ and $L_{ij}=b_i^{\top}b_j$.
Following the neighborhood formulation in REPA, kernel values are centered by their corresponding row means:
\begin{equation}
	\begin{aligned}
		\bar{K}_{ij}
		=
		K_{ij}-\frac{1}{n}\sum_{r=1}^{n}K_{ir}, \quad \bar{L}_{ij}
		=
		L_{ij}-\frac{1}{n}\sum_{r=1}^{n}L_{ir}.
	\end{aligned}
	\label{eq:cknna_centering}
\end{equation}
Let $\mathcal{N}_{K}^{k}(i)$ and $\mathcal{N}_{L}^{k}(i)$ denote the indices of the $k$ most similar images to image $i$ under each kernel, excluding the image itself.
We retain a pair only when it belongs to both neighborhoods:
\begin{equation}
	\alpha_{KL}(i,j)
	=
	\mathbf{1}
	\left[
	j\in
	\mathcal{N}_{K}^{k}(i)
	\cap
	\mathcal{N}_{L}^{k}(i)
	\right].
	\label{eq:cknna_neighbors}
\end{equation}
The neighborhood alignment is
\begin{equation}
	\mathcal{A}_{k}(K,L)
	=
	\frac{1}{(n-1)^2}
	\sum_{i=1}^{n}\sum_{j=1}^{n}
	\alpha_{KL}(i,j)\bar{K}_{ij}\bar{L}_{ij}.
	\label{eq:cknna_alignment}
\end{equation}
The normalized score is then calculated as:
\begin{equation}
	\operatorname{CKNNA}(K,L)
	=
	\frac{
		\mathcal{A}_{k}(K,L)
	}{
		\sqrt{
			\mathcal{A}_{k}(K,K)
			\mathcal{A}_{k}(L,L)
		}
	}.
	\label{eq:cknna_score}
\end{equation}
Each self-alignment term uses the neighborhood defined by its own kernel.
Higher scores indicate stronger agreement between the local relationships among images in the two representation spaces.

For evaluation, we randomly select $10{,}000$ images from the ImageNet validation set and set $k=10$. We spatially average the unprojected diffusion hidden features and the dense patch features from a frozen DINOv2-g encoder. The resulting image vectors are $\ell_2$ normalized before kernel construction. Class tokens are excluded. All comparisons use the same image subset and feature processing. Neighborhoods are computed over the complete evaluation subset, yielding an image-level alignment score.

\end{document}